\RequirePackage{fix-cm}
\PassOptionsToPackage{table}{xcolor}
\documentclass[11pt,letterpaper]{article}
\usepackage[utf8]{inputenc}
\usepackage[T1]{fontenc}
\usepackage{lmodern}
\usepackage[margin=1in, top=1in, bottom=1in]{geometry}
\usepackage{setspace}
\usepackage{xcolor}
\definecolor{purple}{RGB}{118,0,168}
\usepackage[colorlinks=true,linkcolor=blue!60!black,citecolor=blue!60!black,urlcolor=blue!60!black]{hyperref}
\usepackage{url}
\usepackage{cite}
\usepackage{booktabs}
\usepackage{array}
\usepackage{amsfonts}
\usepackage{nicefrac}
\usepackage{microtype}
\usepackage{amsmath,amssymb}
\usepackage{mathtools}
\usepackage{bm}
\usepackage{graphicx}
\usepackage{multirow}
\usepackage{subcaption}
\usepackage[font=small,labelfont=bf,skip=6pt]{caption}
\usepackage{tikz}
\usepackage{pgfplots}
\pgfplotsset{compat=1.18}
\usepackage{enumitem}

\usepackage{etoolbox}
\usepackage{adjustbox}
\let\origresizebox\resizebox
\renewcommand{\resizebox}[3]{%
  \sbox0{#3}%
  \ifdim\wd0>#1\relax
    \origresizebox{#1}{#2}{\usebox0}%
  \else
    \usebox0%
  \fi
}
\BeforeBeginEnvironment{tabular}{\begin{adjustbox}{max width=\textwidth}}
\AfterEndEnvironment{tabular}{\end{adjustbox}}
\newcommand{\method}{DyG-LA}

\newcommand{\appref}[1]{Appendix~\ref{#1}}
\newcommand{\R}{\mathbb{R}}
\newcommand{\vect}[1]{\bm{#1}}
\newcommand{\mat}[1]{\mathbf{#1}}
\DeclareMathOperator{\softplus}{softplus}
\DeclareMathOperator{\softmax}{softmax}

\begin{document}

\renewcommand{\thefootnote}{\fnsymbol{footnote}}
\begin{center}
  {\LARGE\bfseries \method: Dynamic Graph Learning via Linear Attention\\[4pt]
  and Recurrent Matrix States\par}
  \vskip 1.2em
  {\large\textbf{Hayatullah Hassanpour} \qquad \textbf{Josue Obregon}\footnote{Corresponding author. Source code and reproduction scripts: \url{https://github.com/hayat711/DyG-LA}.}\par}
  \vskip 0.45em
  {\small Department of Data Science, Seoul National University of Science and Technology, South Korea\par}
  \vskip 0.25em
  {\small\texttt{hayyat@seoultech.ac.kr}, \quad \texttt{jobregon@seoultech.ac.kr}\par}
\end{center}
\setcounter{footnote}{0}
\renewcommand{\thefootnote}{\arabic{footnote}}
\vskip 1.0em

\begin{quote}
\small
\noindent\textbf{Abstract.}\ Continuous-time dynamic graphs (CTDGs) represent interactions as timestamped events, as in social, e-learning, and decentralized finance (DeFi) networks. Existing models trade sequence cost against memory capacity: Transformer encoders become expensive on long histories unless events are merged into coarse patches, while memory-based models compress each node's history into a single vector where different behaviors can overwrite each other. We propose \method{}, which pairs a chunked linear-attention sequence encoder (RWKV-6), whose cost scales linearly on long histories, with multi-head Matrix-Valued Hidden States (MVHS) that store each node's memory in separate matrix subspaces rather than a single vector. \method{} also uses recency-weighted shared-neighbor counts, learns adaptive weights over its components for each prediction, and is trained with a causal mix of random and past-edge negative examples (without future leakage). Across twelve DyGLib benchmarks (3 seeds), \method{} outperforms eight published baselines trained with random negatives on 9 of 12 datasets under both Historical ($87.17\%$ macro AP) and Inductive ($83.90\%$) evaluation, and stays ahead of DyGFormer and GraphMixer retrained with the same objective on UCI and on Wikipedia Historical evaluation. This training also improves frozen-backbone node classification by $1.73$ to $2.70$ ROC-AUC points over random-only training. On UCI and Wikipedia, \method{} trains $2.66\text{--}2.80\times$ faster per epoch than DyGFormer, and at history length $2048$ its encoder uses $2.86\times$ less GPU memory than unpatched DyGFormer. On the $12.58$M-event DeXposure DeFi network, singular value decomposition (SVD) of the learned MVHS matrices enables direct inspection of single-role and multi-role entities without a separate explanation model.

\end{quote}
\vskip 0.6em


\section{Introduction}
\label{sec:intro}

Graphs are a standard representation for relational data. Although they are often modeled as static topologies, most real-world networks evolve over time as nodes and edges appear, disappear, and change. Capturing this temporal evolution is essential in social interactions~\cite{kumar2019jodie}, email communications~\cite{rossi2020tgn}, online learning platforms, and financial transaction networks~\cite{motie2024fraud}.

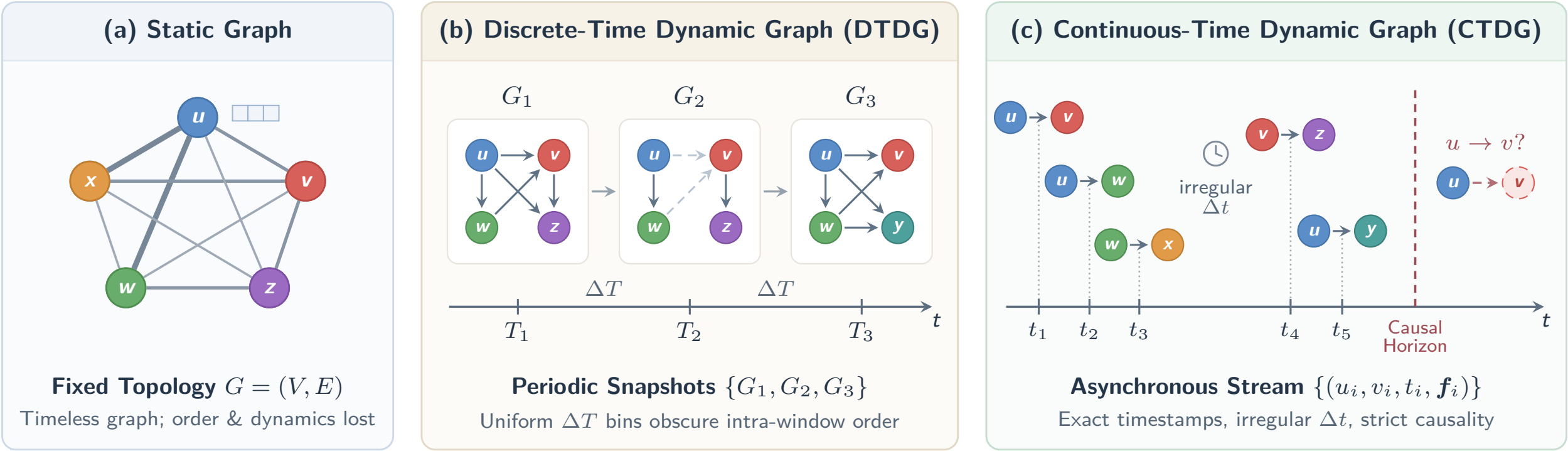
\begin{figure*}[t]
\centering
\resizebox{\textwidth}{!}{%
\begin{tikzpicture}[
    >=stealth,
    font=\sffamily,
    cardhdr/.style={font=\sffamily\bfseries\fontsize{8.3}{10}\selectfont, text=inkHdr},
    cardsub/.style={font=\sffamily\bfseries\fontsize{7.8}{9.5}\selectfont, text=inkHdr},
    carddesc/.style={font=\sffamily\fontsize{6.9}{8.5}\selectfont, text=inkMuted},
    gnode/.style={circle, inner sep=0pt, minimum size=13pt, text=white, font=\sffamily\itshape\bfseries\fontsize{7.5}{8}\selectfont, line width=0.55pt},
    snode/.style={circle, inner sep=0pt, minimum size=10.5pt, text=white, font=\sffamily\itshape\bfseries\fontsize{6.4}{7}\selectfont, line width=0.45pt},
    nu/.style={fill=nodeU, draw=nodeUB},
    nv/.style={fill=nodeV, draw=nodeVB},
    nw/.style={fill=nodeW, draw=nodeWB},
    nx/.style={fill=nodeX, draw=nodeXB},
    nz/.style={fill=nodeZ, draw=nodeZB},
    ny/.style={fill=nodeY, draw=nodeYB},
    dedge/.style={->, draw=edgeCol, line width=0.65pt, shorten >=1.0pt, shorten <=0.8pt},
    fedge/.style={->, draw=edgeFaint, line width=0.6pt, densely dashed, shorten >=1.0pt, shorten <=0.8pt},
]

\definecolor{inkHdr}{HTML}{243447}
\definecolor{inkMuted}{HTML}{556575}
\definecolor{edgeCol}{HTML}{607286}
\definecolor{edgeFaint}{HTML}{B8C4D0}
\definecolor{axisCol}{HTML}{5C6E80}
\definecolor{horizonCol}{HTML}{9E4A52}

\definecolor{blueFill}{HTML}{FAFBFD}
\definecolor{blueHdr}{HTML}{F1F5FA}
\definecolor{blueBdr}{HTML}{CDD9E7}
\definecolor{blueRule}{HTML}{DEE7F2}

\definecolor{sandFill}{HTML}{FDFBF7}
\definecolor{sandHdr}{HTML}{F7F2E8}
\definecolor{sandBdr}{HTML}{E2D8C7}
\definecolor{sandRule}{HTML}{ECE4D6}

\definecolor{sageFill}{HTML}{F9FCFA}
\definecolor{sageHdr}{HTML}{EEF6F1}
\definecolor{sageBdr}{HTML}{C8DDD0}
\definecolor{sageRule}{HTML}{DBEADF}

\definecolor{nodeU}{HTML}{5B8EC9}  \definecolor{nodeUB}{HTML}{4674AA}
\definecolor{nodeV}{HTML}{D8605A}  \definecolor{nodeVB}{HTML}{B64843}
\definecolor{nodeW}{HTML}{68AD6B}  \definecolor{nodeWB}{HTML}{4D8D50}
\definecolor{nodeX}{HTML}{E19B48}  \definecolor{nodeXB}{HTML}{BE7D31}
\definecolor{nodeZ}{HTML}{9A6BC1}  \definecolor{nodeZB}{HTML}{7C4FA2}
\definecolor{nodeY}{HTML}{4EA09D}  \definecolor{nodeYB}{HTML}{397E7B}
\definecolor{nodeVSoft}{HTML}{F9E7E6}

\begin{scope}
    \clip[rounded corners=4.5pt] (0.00,0.00) rectangle (4.55,5.20);
    \fill[blueFill] (0.00,0.00) rectangle (4.55,5.20);
    \fill[blueHdr]  (0.00,4.52) rectangle (4.55,5.20);
    \draw[blueRule, line width=0.45pt] (0.00,4.52) -- (4.55,4.52);
\end{scope}
\draw[blueBdr, line width=0.6pt, rounded corners=4.5pt] (0.00,0.00) rectangle (4.55,5.20);

\node[cardhdr] at (2.275, 4.86) {(a) Static Graph};

\node[gnode, nu] (au) at (2.275, 3.86) {u};
\node[gnode, nx] (ax) at (1.02,  3.12) {x};
\node[gnode, nv] (av) at (3.53,  3.12) {v};
\node[gnode, nw] (aw) at (1.44,  1.88) {w};
\node[gnode, nz] (az) at (3.11,  1.88) {z};

\foreach \i in {0,1,2} {
    \filldraw[fill=blueHdr, draw=nodeUB!55, line width=0.4pt]
        ({2.68 + \i*0.18}, 3.82) rectangle ({2.86 + \i*0.18}, 4.00);
}

\draw[edgeCol!85, line width=1.85pt] (au) -- (ax);
\draw[edgeCol!85, line width=1.85pt] (au) -- (aw);
\draw[edgeCol!75, line width=1.10pt] (au) -- (av);
\draw[edgeCol!75, line width=1.10pt] (ax) -- (av);
\draw[edgeCol!75, line width=1.10pt] (aw) -- (az);
\draw[edgeCol!75, line width=1.10pt] (av) -- (az);
\draw[edgeCol!60, line width=0.75pt] (au) -- (az);
\draw[edgeCol!60, line width=0.75pt] (ax) -- (aw);
\draw[edgeCol!60, line width=0.75pt] (ax) -- (az);
\draw[edgeCol!60, line width=0.75pt] (aw) -- (av);

\node[gnode, nu] at (au) {u};
\node[gnode, nx] at (ax) {x};
\node[gnode, nv] at (av) {v};
\node[gnode, nw] at (aw) {w};
\node[gnode, nz] at (az) {z};

\node[cardsub]  at (2.275, 0.72) {Fixed Topology $G = (V, E)$};
\node[carddesc] at (2.275, 0.34) {Timeless graph; order \& dynamics lost};

\begin{scope}
    \clip[rounded corners=4.5pt] (4.88,0.00) rectangle (11.12,5.20);
    \fill[sandFill] (4.88,0.00) rectangle (11.12,5.20);
    \fill[sandHdr]  (4.88,4.52) rectangle (11.12,5.20);
    \draw[sandRule, line width=0.45pt] (4.88,4.52) -- (11.12,4.52);
\end{scope}
\draw[sandBdr, line width=0.6pt, rounded corners=4.5pt] (4.88,0.00) rectangle (11.12,5.20);

\node[cardhdr] at (8.00, 4.86) {(b) Discrete-Time Dynamic Graph (DTDG)};

\foreach \cx/\lbl in {6.00/G_1, 8.00/G_2, 10.00/G_3} {
    \filldraw[fill=white, draw=sandBdr!90!black!45, line width=0.45pt, rounded corners=3.5pt]
        ({\cx - 0.82}, 2.16) rectangle ({\cx + 0.82}, 3.84);
    \node[font=\sffamily\fontsize{8.2}{9}\selectfont, text=inkHdr] at (\cx, 4.10) {$\lbl$};
}
\draw[->, draw=axisCol!65, line width=0.65pt] (6.86, 3.00) -- (7.14, 3.00);
\draw[->, draw=axisCol!65, line width=0.65pt] (8.86, 3.00) -- (9.14, 3.00);

\node[snode, nu] (g1u) at (5.58, 3.42) {u};
\node[snode, nv] (g1v) at (6.42, 3.42) {v};
\node[snode, nw] (g1w) at (5.58, 2.58) {w};
\node[snode, nz] (g1z) at (6.42, 2.58) {z};
\draw[dedge] (g1u) -- (g1v);
\draw[dedge] (g1u) -- (g1w);
\draw[dedge] (g1u) -- (g1z);
\draw[dedge] (g1v) -- (g1z);
\draw[dedge] (g1w) -- (g1v);

\node[snode, nu] (g2u) at (7.58, 3.42) {u};
\node[snode, nv] (g2v) at (8.42, 3.42) {v};
\node[snode, nw] (g2w) at (7.58, 2.58) {w};
\node[snode, nz] (g2z) at (8.42, 2.58) {z};
\draw[fedge] (g2u) -- (g2v);
\draw[dedge] (g2u) -- (g2w);
\draw[dedge] (g2v) -- (g2z);
\draw[fedge] (g2w) -- (g2v);

\node[snode, nu] (g3u) at (9.58,  3.42) {u};
\node[snode, nv] (g3v) at (10.42, 3.42) {v};
\node[snode, nw] (g3w) at (9.58,  2.58) {w};
\node[snode, ny] (g3y) at (10.42, 2.58) {y};
\draw[dedge] (g3u) -- (g3v);
\draw[dedge] (g3u) -- (g3w);
\draw[dedge] (g3u) -- (g3y);
\draw[dedge] (g3w) -- (g3v);
\draw[dedge] (g3w) -- (g3y);

\draw[->, draw=axisCol, line width=0.7pt] (5.20, 1.66) -- (10.82, 1.66);
\node[font=\sffamily\itshape\fontsize{7.5}{8}\selectfont, text=inkHdr] at (10.86, 1.50) {t};
\foreach \tx/\tlbl in {6.00/T_1, 8.00/T_2, 10.00/T_3} {
    \draw[axisCol, line width=0.65pt] (\tx, 1.57) -- (\tx, 1.75);
    \node[font=\sffamily\fontsize{7.6}{8.5}\selectfont, text=inkHdr] at (\tx, 1.37) {$\tlbl$};
}
\node[font=\sffamily\fontsize{7.2}{8}\selectfont, text=inkMuted] at (7.00, 1.88) {$\Delta T$};
\node[font=\sffamily\fontsize{7.2}{8}\selectfont, text=inkMuted] at (9.00, 1.88) {$\Delta T$};

\node[cardsub]  at (8.00, 0.72) {Periodic Snapshots $\{G_1, G_2, G_3\}$};
\node[carddesc] at (8.00, 0.34) {Uniform $\Delta T$ bins obscure intra-window order};

\begin{scope}
    \clip[rounded corners=4.5pt] (11.45,0.00) rectangle (18.20,5.20);
    \fill[sageFill] (11.45,0.00) rectangle (18.20,5.20);
    \fill[sageHdr]  (11.45,4.52) rectangle (18.20,5.20);
    \draw[sageRule, line width=0.45pt] (11.45,4.52) -- (18.20,4.52);
\end{scope}
\draw[sageBdr, line width=0.6pt, rounded corners=4.5pt] (11.45,0.00) rectangle (18.20,5.20);

\node[cardhdr] at (14.825, 4.86) {(c) Continuous-Time Dynamic Graph (CTDG)};

\draw[->, draw=axisCol, line width=0.7pt] (11.68, 1.66) -- (17.94, 1.66);
\node[font=\sffamily\itshape\fontsize{7.5}{8}\selectfont, text=inkHdr] at (17.95, 1.50) {t};

\draw[densely dotted, draw=axisCol!55, line width=0.55pt] (12.06, 3.83) -- (12.06, 1.66);
\node[snode, nu] (c1u) at (11.73, 3.86) {u};
\node[snode, nv] (c1v) at (12.39, 3.86) {v};
\draw[dedge] (c1u) -- (c1v);

\draw[densely dotted, draw=axisCol!55, line width=0.55pt] (12.65, 3.09) -- (12.65, 1.66);
\node[snode, nu] (c2u) at (12.32, 3.12) {u};
\node[snode, nw] (c2w) at (12.98, 3.12) {w};
\draw[dedge] (c2u) -- (c2w);

\draw[densely dotted, draw=axisCol!55, line width=0.55pt] (13.23, 2.35) -- (13.23, 1.66);
\node[snode, nw] (c3w) at (12.90, 2.38) {w};
\node[snode, nx] (c3x) at (13.56, 2.38) {x};
\draw[dedge] (c3w) -- (c3x);

\draw[axisCol!80, line width=0.6pt] (14.12, 3.44) circle (0.14);
\draw[axisCol!80, line width=0.6pt, line cap=round] (14.12, 3.44) -- (14.12, 3.53);
\draw[axisCol!80, line width=0.6pt, line cap=round] (14.12, 3.44) -- (14.19, 3.41);
\node[font=\sffamily\fontsize{6.7}{7.7}\selectfont, text=inkMuted, align=center] at (14.12, 2.94) {irregular\\[-1pt]$\Delta t$};

\draw[densely dotted, draw=axisCol!55, line width=0.55pt] (14.99, 3.63) -- (14.99, 1.66);
\node[snode, nv] (c4v) at (14.66, 3.66) {v};
\node[snode, nz] (c4z) at (15.32, 3.66) {z};
\draw[dedge] (c4v) -- (c4z);

\draw[densely dotted, draw=axisCol!55, line width=0.55pt] (15.59, 2.51) -- (15.59, 1.66);
\node[snode, nu] (c5u) at (15.26, 2.54) {u};
\node[snode, ny] (c5y) at (15.92, 2.54) {y};
\draw[dedge] (c5u) -- (c5y);

\foreach \tx/\tlbl in {12.06/t_1, 12.65/t_2, 13.23/t_3, 14.99/t_4, 15.59/t_5} {
    \draw[axisCol, line width=0.65pt] (\tx, 1.57) -- (\tx, 1.75);
    \node[font=\sffamily\fontsize{7.2}{8}\selectfont, text=inkHdr] at (\tx, 1.38) {$\tlbl$};
}

\draw[horizonCol, line width=0.75pt, dash pattern=on 2.6pt off 2.0pt] (16.44, 1.66) -- (16.44, 4.24);
\node[font=\sffamily\fontsize{6.3}{7.1}\selectfont, text=horizonCol, align=center] at (16.44, 1.32) {Causal\\[-1pt]Horizon};

\node[snode, nu] (qru) at (16.88, 3.10) {u};
\node[snode, fill=nodeVSoft, draw=nodeV, densely dashed, text=nodeVB] (qrv) at (17.64, 3.10) {v};
\draw[->, draw=horizonCol!80, line width=0.7pt, densely dashed, shorten >=1.2pt, shorten <=1.0pt] (qru) -- (qrv);
\node[font=\sffamily\fontsize{7.4}{8}\selectfont, text=horizonCol] at (17.26, 3.58) {$u \to v?$};

\node[cardsub]  at (14.825, 0.72) {Asynchronous Stream $\{(u_i, v_i, t_i, \vect{f}_i)\}$};
\node[carddesc] at (14.825, 0.34) {Exact timestamps, irregular $\Delta t$, strict causality};

\end{tikzpicture}%
}
\caption{Comparison of graph representations across temporal granularity. (a)~Static graphs collapse all interactions into a single timeless topology $G=(V,E)$. (b)~Discrete-Time Dynamic Graphs (DTDGs) sample periodic snapshots $\{G_1, G_2, G_3\}$ at fixed intervals $\Delta T$, obscuring intra-window event ordering. (c)~Continuous-Time Dynamic Graphs (CTDGs) represent interactions as an asynchronous event stream $\{(u_i, v_i, t_i, \vect{f}_i)\}$ with exact timestamps, irregular inter-event intervals $\Delta t$, evolving node/edge sets, and strict causal forecasting across the prediction horizon.}
\label{fig:ctdg_overview}
\end{figure*}

Dynamic graph models extend static graphs to capture these temporal changes~\cite{kazemi2020representation}. They are generally grouped into two categories based on how time is represented (Figure~\ref{fig:ctdg_overview}). Discrete-Time Dynamic Graphs (DTDGs) represent evolution as a sequence of static snapshots taken at fixed intervals; this snapshot aggregation quantizes time and obscures the exact ordering and frequency of events within each window. Continuous-Time Dynamic Graphs (CTDGs) avoid this aggregation by recording each interaction as a timestamped event $(u, v, t, \vect{f})$, preserving fine-grained chronological order.

Learning on CTDGs involves four practical challenges. First, temporal dependencies span wide time horizons: bursts unfold within seconds, whereas recurring ties span days or months. Standard exponential decay underflows across such long inter-event gaps. Second, nodes are structurally heterogeneous: a single node may participate in distinct relational contexts at the same time. In a decentralized finance (DeFi) network, for example, a protocol or wallet may act concurrently as a liquidity provider, borrower, and market maker~\cite{zheng2023defi}. Third, practical deployment requires bounded GPU memory and linear scaling with sequence length. Fourth, standard CTDG training pairs positive edges only with uniform random negatives, whereas evaluation increasingly uses harder \emph{historical} and \emph{inductive} negative sampling~\cite{poursafaei2022edgebank,daniluk2023temporal}. This mismatch creates a train--test distribution shift.

Existing approaches address subsets of these challenges. Memory-based methods such as JODIE~\cite{kumar2019jodie} and TGN~\cite{rossi2020tgn} maintain per-node state vectors updated via RNNs. Compressing all relational history into a flat $\R^D$ vector, however, leaves the state prone to catastrophic interference~\cite{french1999catastrophic}, in which distinct relational contexts overwrite one another. Sequence-based Transformer methods such as DyGFormer~\cite{yu2023dygformer} capture long-range dependencies, yet incur quadratic $\mathcal{O}((L/p)^2)$ self-attention cost unless events are grouped into coarse patches of size $p$. State Space Models (SSMs) such as DyG-Mamba~\cite{li2024dygmamba} and DyGMamba~\cite{ding2024dygmamba} scale linearly with sequence length, but pure sequential scanners lack multi-subspace matrix memory and time-aware pairwise co-occurrence routing.

We propose \method{} (Dynamic Graph Learning via Linear Attention and Recurrent Matrix States), which targets these limitations by coupling multi-head matrix node memory, chunked linear-attention sequence encoding, and local neighborhood structure under a causal past-edge negative-sampling objective. Instead of running memory and sequence branches independently, \method{} links them in both directions: a global context vector conditions the linear-attention scan, and the resulting sequence summary queries each node's matrix memory. The retrieved memory vectors then guide local 1-hop cross-attention alongside recency-weighted shared-neighbor counts before adaptive gate fusion.

Our contributions are as follows:
\begin{enumerate}[leftmargin=*,itemsep=2pt]
\item \textbf{Multi-Head Matrix-Valued Hidden States (MVHS):} We replace flat $\R^D$ node memory vectors with multi-head matrix states $\mat{M}_u \in \R^{H \times D_h \times D_h}$ updated with sparse top-1 head routing and heavy-tailed power-law decay, so that distinct relational roles can occupy separate subspaces instead of overwriting a single vector.
\item \textbf{Chunked Linear-Attention Sequence Encoding:} We encode each node's recent interaction sequence with a chunked RWKV-6 linear-attention encoder~\cite{peng2023rwkv,peng2024eagle} ($\mathcal{O}(L\cdot K)$ complexity, $K=\min(64,L)$) that keeps single-event resolution, scales linearly in memory for long histories ($L \gg K$), and queries MVHS associatively.
\item \textbf{Time-Aware Co-Occurrence, Adaptive Gate Fusion, and Causal Negative Sampling:} We combine memory-conditioned 1-hop cross-attention with recency-weighted neighbor co-occurrence (regularized by branch dropout) and learned 4-way gate fusion. Training with a causal mix of random and past-edge negatives ($\rho_{\text{hard}}=0.5$) narrows the gap between random training and hard-negative evaluation without future leakage (Table~\ref{tab:matched_2x2}).
\item \textbf{Empirical Evaluation and SVD Interpretability:} We evaluate on 12 DyGLib link-prediction benchmarks, 3 dynamic node-classification benchmarks, runtime/scaling benchmarks, and the $12.58$M-event DeXposure DeFi network~\cite{wu2025dexposure}. On the DyGLib benchmarks, \method{} reaches $87.17\%$ Historical and $83.90\%$ Inductive Macro AP, against $83.35\%$ and $81.55\%$ for the strongest published baseline, DyG-Mamba (Table~\ref{tab:main_prediction}). It trains $2.66\text{--}2.80\times$ faster per epoch than DyGFormer on UCI and Wikipedia, its sequence encoder uses $2.86\times$ less peak GPU memory than full-resolution DyGFormer at $L=2048$, and its learned node states support direct SVD inspection.
\end{enumerate}

The source code and reproduction scripts are publicly available at \url{https://github.com/hayat711/DyG-LA}. The remainder of this paper is organized as follows. Section~\ref{sec:related} reviews related work, Section~\ref{sec:prelim} defines the problem formulation and notation, and Section~\ref{sec:method} presents the \method{} architecture and training objective. Section~\ref{sec:experiments} describes the experimental setup, Section~\ref{sec:results} reports main results, ablations, and efficiency scaling, Section~\ref{sec:discussion} discusses the findings and limitations, Section~\ref{sec:interpretability} presents the DeXposure interpretability study, and Section~\ref{sec:conclusion} concludes the paper.

\section{Related Work}
\label{sec:related}

Methods for learning on Continuous-Time Dynamic Graphs fall into three architectural paradigms, and a further line of work studies temporal evaluation protocols. Table~\ref{tab:related_taxonomy} summarizes the taxonomy and how \method{} responds to each limitation.

\begin{table*}[tbp]
\centering
\caption{Taxonomy of CTDG learning approaches and how \method{} addresses their limitations.}
\label{tab:related_taxonomy}
\small
\setlength{\tabcolsep}{6pt}
\begin{tabular}{@{}p{3.4cm}p{4.6cm}p{4.1cm}p{4.1cm}@{}}
\toprule
\textbf{Paradigm} & \textbf{Representative Methods} & \textbf{Main Limitation} & \textbf{\method{} Response} \\
\midrule
Transformer-based & DyGFormer~\cite{yu2023dygformer}, TGAT~\cite{xu2020tgat}, TCL~\cite{wang2021tcl} & $\mathcal{O}((L/p)^2)$ attention cost or coarse event patching & Chunked RWKV-6 scan ($\mathcal{O}(L\cdot K)$, full resolution) \\
\addlinespace
State-Space \& Memory & TGN~\cite{rossi2020tgn}, JODIE~\cite{kumar2019jodie}, DyG-Mamba~\cite{li2024dygmamba}, DyRep~\cite{trivedi2019dyrep} & 1D vector state $\rightarrow$ forgetting \& role interference & MVHS: multi-head matrix memory + power-law decay \\
\addlinespace
Graph / GNN & GraphMixer~\cite{cong2023graphmixer}, CAWN~\cite{wang2021cawn}, TPNet~\cite{lu2024tpnet}, Deep-Graph-Sprints~\cite{eddin2024deepgraphsprints} & Limited temporal depth or unweighted static co-occurrence & Time-aware log-recency co-occurrence + adaptive fusion \\
\bottomrule
\end{tabular}
\end{table*}

\subsection{Transformer-Based and Linear-Attention Approaches}
Self-attention over interaction sequences provides a direct way to model long-range temporal dependencies. TGAT~\cite{xu2020tgat} introduced temporal graph attention with continuous Bochner time encodings, and TCL~\cite{wang2021tcl} added a contrastive Transformer over temporal neighborhoods. DyGFormer~\cite{yu2023dygformer} paired neighbor co-occurrence encoding with sequence patching to scale to longer histories, while FreeDyG~\cite{tian2024freedyg} combined MLP-Mixer layers with frequency-domain filtering. Because standard softmax self-attention scales as $\mathcal{O}((L/p)^2)$, longer histories require grouping multiple events into coarser patches ($p > 1$).

To keep single-event resolution with linear memory scaling, \method{} uses a dual-form chunked RWKV-6 backbone~\cite{peng2023rwkv,peng2024eagle} from the linear-attention family~\cite{katharopoulos2020transformers,choromanski2021performer}. Recent linear-recurrence and fast-weight architectures (S4~\cite{gu2022s4}, Mamba~\cite{gu2024mamba}, fast-weight programmers~\cite{schlag2021fastweight}, and xLSTM~\cite{beck2024xlstm}) similarly show that matrix-valued recurrent states can approach attention expressivity at linear memory cost.

\subsection{State-Space and Memory-Based Approaches}
Memory-based models maintain per-node states updated recursively as events arrive. JODIE~\cite{kumar2019jodie} used coupled RNN trajectory embeddings, DyRep~\cite{trivedi2019dyrep} modeled temporal point processes with attention-based updates, TGN~\cite{rossi2020tgn} combined lazy message passing with GRU memory updates, and APAN~\cite{wang2021apan} decoupled propagation asynchronously. More recently, SSM-based methods have introduced selective linear recurrences to dynamic graphs: DyG-Mamba~\cite{li2024dygmamba} and DyGMamba~\cite{ding2024dygmamba} integrate Mamba blocks with continuous time intervals, STG-Mamba~\cite{li2024stgmamba} extends SSMs to spatial-temporal forecasting, and Li et al.~\cite{li2024ssmfirstprinciples} study temporal graphs from state-space first principles.

Across these memory models, each node's full history is compressed into a flat 1D vector $\vect{h}_u \in \R^D$, leaving distant or multi-role interactions prone to overwriting and interference~\cite{french1999catastrophic}. Building on Neural Turing Machines~\cite{graves2014ntm}, Mixture-of-Memories routing~\cite{du2025mom}, and Ebbinghaus forgetting~\cite{ebbinghaus1885memory}, \method{} expands node memory to multi-head $H \times D_h \times D_h$ Matrix-Valued Hidden States (MVHS) updated with non-negative simplex keys and power-law decay. This matrix structure also allows direct SVD inspection of learned subspaces without a separate explanation model.

\subsection{Graph, Walk, and Co-Occurrence Approaches}
A third family summarizes local topology through random walks, MLPs, or neighborhood statistics. CAWN~\cite{wang2021cawn} extracts causal anonymous walks to capture temporal motifs, GraphMixer~\cite{cong2023graphmixer} shows that an MLP-Mixer with fixed time encodings performs competitively, TPNet~\cite{lu2024tpnet} propagates random-walk temporal features, and Deep-Graph-Sprints~\cite{eddin2024deepgraphsprints} targets low-latency inference with learnable recurrent node-state updates. Yet static neighborhood summaries can over-rely on unweighted repeat counts or leak future interactions if causal filtering is omitted. \method{} addresses both points by filtering neighbors causally ($t_i < t$), weighting shared-neighbor counts by recency with branch dropout during training, and combining all four streams via adaptive gate fusion~\cite{han2021dynamic,fedus2022switch}.

\subsection{Negative Sampling and Evaluation Protocols}
Poursafaei et al.~\cite{poursafaei2022edgebank} showed that uniform random negative sampling overestimates CTDG performance and introduced historical and inductive negative sampling alongside the non-parametric EdgeBank baseline. Later studies noted that simple recency heuristics remain competitive under hard negatives~\cite{daniluk2023temporal}, that curriculum hard-negative mining narrows the train--test gap~\cite{chen2025curnm}, and that high edge-repetition rates inflate scores on standard benchmarks compared to low-repetition suites such as TGB-Seq~\cite{yi2025tgbseq}. Here we train \method{} with a causal mix of random and past-edge negatives and report both non-parametric recency baselines and matched multi-model controls in \appref{app:supp_empirical} to separate architectural gains from training-sampler effects.


\section{Preliminaries}
\label{sec:prelim}

\subsection{Continuous-Time Dynamic Graphs}
A Continuous-Time Dynamic Graph (CTDG) is a chronologically ordered stream of timestamped interaction events~\cite{kazemi2020representation}:
\begin{equation}
\mathcal{G} = \big( (u_i, v_i, t_i, \vect{f}_i) \big)_{i=1}^{|\mathcal{E}|}, \quad t_1 \leq t_2 \leq \cdots \leq t_{|\mathcal{E}|},
\end{equation}
where $u_i, v_i \in \mathcal{V}$ are the source and destination nodes, $t_i \in \R_{\ge 0}$ is the event timestamp, and $\vect{f}_i \in \R^{d_f}$ is the edge feature vector. Nodes may also carry static features $\vect{x}_u \in \R^{d_n}$. Let $\mathcal{H}_u(t) = \{(u_i, v_i, t_i, \vect{f}_i) \in \mathcal{E} \mid (u_i = u \lor v_i = u) \land t_i < t\}$ denote node $u$'s interaction history strictly prior to time $t$. A temporal graph encoder maps $\mathcal{H}_u(t)$ and $\vect{x}_u$ to a time-dependent representation $\vect{z}_u(t) \in \R^D$.

\subsection{Tasks and Evaluation Protocol}
We study two standard dynamic graph tasks following DyGLib~\cite{yu2023dygformer} and Poursafaei et al.~\cite{poursafaei2022edgebank}, using chronological $70\% / 15\% / 15\%$ train/validation/test splits:
\begin{itemize}[leftmargin=*,itemsep=1pt]
\item \textbf{Dynamic Link Prediction:} Predict whether a candidate interaction $(u, v, t)$ occurs given past history ($t_i < t$), evaluated via Average Precision (AP) and ROC-AUC on both \emph{transductive} (all test edges) and \emph{unseen new-node} splits ($10\%$ of nodes held out from training). Following~\cite{poursafaei2022edgebank,yu2023dygformer}, each positive edge is paired with a negative edge sampled under three strategies (formalized in \appref{app:nss_defs}): \texttt{random} (uniform over nodes), \texttt{historical} (edges observed before the current batch and inactive in it), and \texttt{inductive} (edges observed before the current batch but not before the evaluation period, and inactive in the current batch).
\item \textbf{Dynamic Node Classification:} Predict a node's dynamic state label at interaction time $t$ using a frozen link-prediction backbone and a two-layer MLP classifier, evaluated by Test ROC-AUC.
\end{itemize}
Table~\ref{tab:notation} summarizes the primary notation used throughout the paper.

\begin{table*}[tbp]
\centering
\caption{Summary of primary mathematical notation used in \method{}.}
\label{tab:notation}
\small
\setlength{\tabcolsep}{5pt}
\begin{tabular}{@{}>{\raggedright\arraybackslash}p{3.8cm}>{\raggedright\arraybackslash}p{4.7cm} @{\hspace{10pt}} >{\raggedright\arraybackslash}p{3.8cm}>{\raggedright\arraybackslash}p{4.7cm}@{}}
\toprule
\textbf{Symbol} & \textbf{Description} & \textbf{Symbol} & \textbf{Description} \\
\midrule
$\mathcal{G}, \mathcal{E}, \mathcal{V}$ & Dynamic graph, ordered event stream, node set & $\vect{p}_u, \bar{\vect{p}}_{\text{global}}$ & Node MVHS memory readout, global EMA context vector \\
$(u_i, v_i, t_i, \vect{f}_i)$ & Event $i$: source, destination, timestamp, edge feature & $\mathcal{H}_u(t)$ & Interaction history of node $u$ prior to $t$ ($t_i < t$) \\
$\vect{x}_u \in \R^{d_n}, \vect{f}_i \in \R^{d_f}$ & Static node features ($d_n$) and edge features ($d_f$) & $\vect{z}_u(t) \in \R^D$ & Final time-dependent node representation at time $t$ \\
$D, H, D_h$ & Hidden dim.\ ($D{=}128$), heads ($H{=}8$), $D_h {=} D/H$ & $\mat{S}_\tau^{(h)} \in \R^{D_h \times D_h}$ & Recurrent RWKV-6 matrix state for head $h$ at step $\tau$ \\
$\mat{M}_u \in \R^{H \times D_h \times D_h}$ & Persistent multi-head Matrix-Valued Hidden State & $\vect{q}_\tau, \vect{k}_\tau, \vect{v}_\tau, \vect{w}_\tau$ & RWKV-6 query, positive key, value, and decay vectors \\
$\Delta\mat{M}_h = \vect{f}_q^{(h)}(\tilde{\vect{f}}_k^{(h)})^\top$ & Asymmetric outer-product update with simplex key $\tilde{\vect{f}}_k^{(h)}$ & $\vect{z}_{\text{seq}}, \vect{z}_{\text{mem}}, \vect{z}_{\text{struct}}, \vect{z}_{\text{co}}$ & Four representation streams in Adaptive Gate Fusion \\
$\Delta t = t - t_{\text{last}}(u)$ & Elapsed time since node $u$'s previous interaction & $\vect{g} \in \Delta^3$ & Data-dependent 4-way softmax fusion weights \\
$\bm{\alpha} \in \R^D_{>0}, \bm{\gamma} \in [0,1]^H$ & Learned power-law decay exponent, top-1 write gate & $p_{\text{co}}, \rho_{\text{hard}}$ & Pair-synchronized co-dropout ($0.5$), causal hard-neg ratio ($0.5$) \\
$L, K$ & Max sequence length ($L$), scan chunk size $K{=}\min(64,L)$ & $s(u,v,t)$ & Pairwise link probability score at event time $t$ \\
\bottomrule
\end{tabular}
\end{table*}

\section{Methodology}
\label{sec:method}

\begin{figure*}[tbp]
\centering
\includegraphics[width=\textwidth]{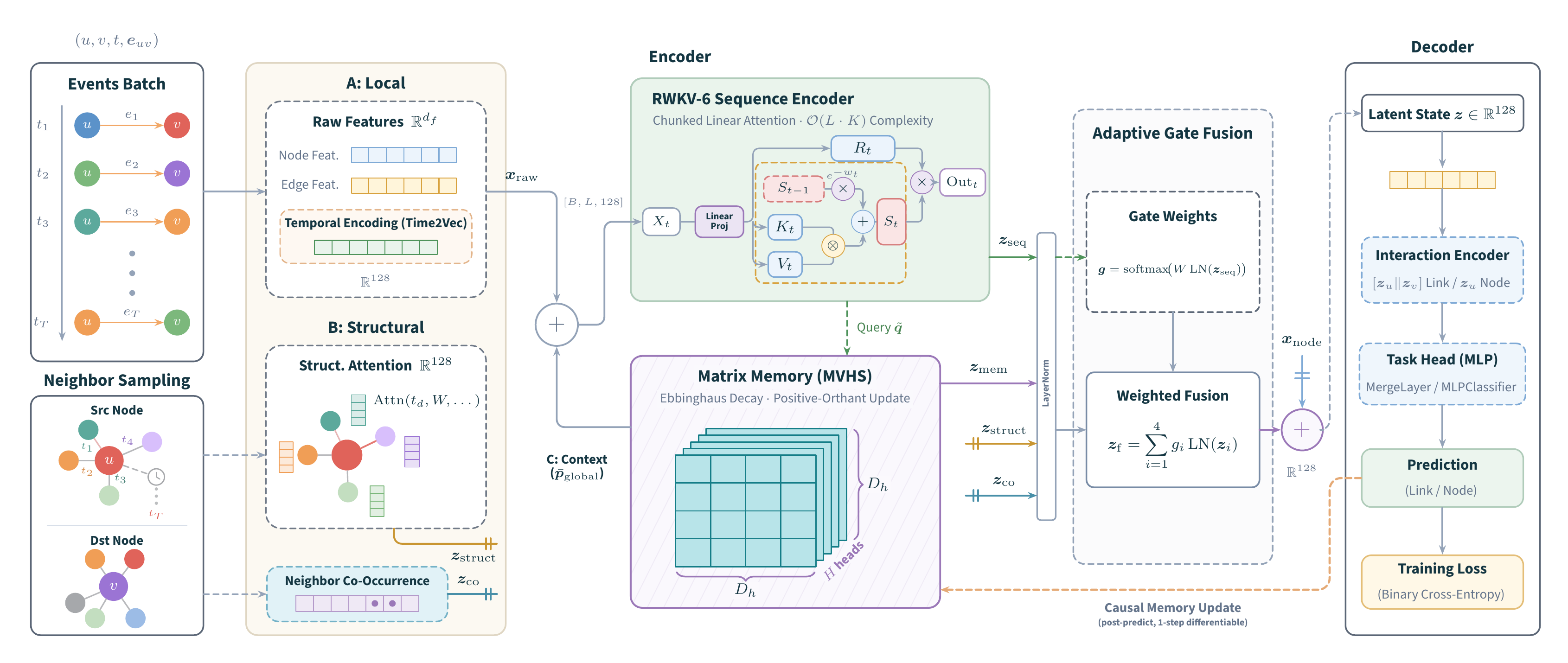}
\caption{Overview of the \method{} architecture ($D{=}128, H{=}8, D_h{=}16$). (Left)~Incoming batches and causal neighbor sampling extract static/edge features, Time2Vec encodings, 1-hop Structural Attention, and multi-scale log-recency Pairwise Neighbor Co-Occurrence. (Center)~The dual-form chunked RWKV-6 encoder ($\mathcal{O}(L\cdot K)$ complexity, $K{=}\min(64, L)$) interacts with multi-head Matrix-Valued Hidden States (MVHS) updated via power-law decay and positive-orthant outer products. (Right)~Adaptive Gate Fusion combines the four normalized streams (with pair-synchronized co-stream dropout during training) and a raw node-feature skip connection prior to MLP link scoring and post-prediction memory updates.}
\label{fig:architecture}
\end{figure*}

\method{} processes each interaction by linking long-term node memory, short-term sequence encoding, and local neighborhood structure (Figure~\ref{fig:architecture}). The branches are not merged only at the output: the global context vector conditions the chunked linear-attention scan, and the resulting sequence summary queries each node's matrix memory. Those memory readouts then condition local neighborhood cross-attention alongside time-aware pairwise co-occurrence before adaptive gate fusion.

\subsection{Multi-Head Matrix Memory (MVHS)}
\label{sec:mvhs}

Memory-based models such as TGN~\cite{rossi2020tgn} and JODIE~\cite{kumar2019jodie} compress a node's entire interaction history into a single vector $\vect{h}_u \in \R^D$, in which unrelated contexts can interfere with one another. To preserve concurrent behavioral contexts, \method{} maintains a persistent multi-head matrix state for every node:
\begin{equation}
\mat{M}_u \in \R^{H \times D_h \times D_h}, \quad D_h = D / H,
\end{equation}
initialized to the identity matrix $\mat{I}_{D_h}$ in each head ($H=8, D_h=16$ for $D=128$). Confining each head to its own $D_h \times D_h$ block follows the design of fast-weight associative memories~\cite{schlag2021fastweight,peng2024eagle,beck2024xlstm}.

\subsubsection{Asymmetric Outer-Product Updates}
When node $u$ participates in an interaction with embedding $\vect{f} \in \R^D$, head $h$ forms an asymmetric rank-one outer product using positive-orthant simplex keys:
\begin{equation}
\begin{aligned}
\Delta\mat{M}_h &= \vect{f}^{(h)}_q \big(\tilde{\vect{f}}^{(h)}_k\big)^\top \in \R^{D_h \times D_h}, \\[4pt]
\tilde{\vect{f}}^{(h)}_k &= D_h \cdot \softmax\!\big(\vect{f}^{(h)}_k\big) \in \R^{D_h}_{>0},
\end{aligned}
\end{equation}
where $\vect{f}^{(h)}_q = W_q^{(h)} \vect{f}$ and $\vect{f}^{(h)}_k = W_k^{(h)} \vect{f}$. Because the key entries are positive and satisfy $\frac{1}{D_h}(\tilde{\vect{f}}^{(h)}_k)^\top \mathbf{1}_{D_h} = 1$, column averaging recovers $\vect{f}^{(h)}_q$ without the sign cancellation that occurs under zero-mean keys.

\subsubsection{Power-Law Temporal Decay and Head Routing}
On real-world dynamic graphs spanning days or months, standard exponential decay $e^{-\bm{\alpha}\Delta t}$ quickly vanishes across large inter-event gaps, which erases stored state and stalls gradients. Following Ebbinghaus forgetting curves~\cite{ebbinghaus1885memory}, \method{} records each node's last-interaction timestamp in 64-bit integer microseconds (avoiding single-precision rounding on large Unix timestamps) and applies heavy-tailed \emph{power-law decay}:
\begin{equation}
\begin{aligned}
\mat{M}^{(h)}_u(t) &= \operatorname{diag}\!\Big((1 + \Delta t_{\text{eff}})^{-\bm{\alpha}^{(h)}}\Big)\,\mat{M}^{(h)}_u(t_{\text{last}}) + \gamma_h \Delta\mat{M}_h, \\[4pt]
\bm{\alpha} &= \softplus\!\big(\bm{\alpha}_{\text{base}} + \operatorname{MLP}_{\text{decay}}(\vect{f})\big) \in \R^D_{>0},
\end{aligned}
\label{eq:powerlaw_decay}
\end{equation}
computed stably in log-space as $\exp(-\bm{\alpha}^{(h)} \log(1 + \Delta t_{\text{eff}}))$, with $\bm{\alpha}_{\text{base}}$ initialized to $-2.2$ ($\alpha_0 \approx 0.105$) and $\Delta t_{\text{eff}} = 0$ on a node's first observed interaction.

To encourage distinct heads to specialize in different behavioral contexts, we route each update to a single active head via straight-through top-1 gating:
\begin{equation}
\begin{aligned}
\vect{p}_{\text{gate}} &= \softmax\!\big(\operatorname{MLP}_{\text{gate}}(\vect{f})\big), \\[4pt]
\vect{m}_{\text{top1}} &= \operatorname{one\_hot}\!\big(\arg\max_h p_{\text{gate},h}\big), \\[4pt]
\bm{\gamma} &= \big(\vect{m}_{\text{top1}} - \operatorname{sg}(\vect{p}_{\text{gate}}) + \vect{p}_{\text{gate}}\big) \odot \vect{p}_{\text{gate}},
\end{aligned}
\label{eq:head_routing}
\end{equation}
where $\operatorname{sg}(\cdot)$ is the stop-gradient operator. Following TGN's lazy message-passing scheme~\cite{rossi2020tgn}, positive interactions in a mini-batch are staged after prediction, deduplicated chronologically so each node's latest event in the batch is retained, and applied differentiably via Eq.~\eqref{eq:powerlaw_decay} the next time the node is queried. Detaching staged features across batches gives 1-step truncated backpropagation into the memory projections without full-graph BPTT overhead.

\subsubsection{Associative Memory Readout}
Given the sequence encoder's temporal summary $\vect{z}_{\text{seq}}$, \method{} retrieves node $u$'s memory representation by combining a static marginal readout with a content-addressed associative query:
\begin{equation}
\begin{aligned}
\vect{z}_{\text{mem}} &= \vect{p}_u \\[3pt]
&= \operatorname{concat}_{h=1}^H \!\left( \frac{1}{2D_h}\mat{M}_u^{(h)}\mathbf{1}_{D_h} + \frac{1}{2}\mat{M}_u^{(h)}\tilde{\vect{q}}_u^{(h)} \right) \in \R^D,
\end{aligned}
\end{equation}
where $\tilde{\vect{q}}_u^{(h)} = \softmax(W_k^{(h)}\vect{z}_{\text{seq}}) \in \R^{D_h}_{>0}$. Unseen cold-start nodes fall back to a global exponential moving average context vector $\bar{\vect{p}}_{\text{global}} = \operatorname{EMA}_{0.99}(\vect{p})$. Memory states and pending buffers are snapshotted and restored across train, validation, and test evaluation splits to prevent state leakage.

\subsection{Chunked Linear-Attention Sequence Encoder}
\label{sec:rwkv}

For each target node $u$ at time $t$, we retrieve up to $L$ most recent preceding interactions ($t_i < t$), compute elapsed times $\Delta t_i = t - t_i$ in double precision, and trim padded trailing positions to the batch's maximum valid length $L_{\text{eff}} \le L$. Each token combines neighbor features $\vect{x}_i$, edge features $\vect{f}_i$, continuous time encoding $\vect{t}_i$, and the global context vector $\bar{\vect{p}}_{\text{global}}$:
\begin{equation}
\vect{f}_{\text{raw}}^{(i)} = W_n \vect{x}_i + W_f \vect{f}_i + W_t \vect{t}_i + \bar{\vect{p}}_{\text{global}}, \quad i \in \{1,\dots,L_{\text{eff}}\}.
\end{equation}

Two RWKV-6 linear-attention blocks~\cite{peng2024eagle} scan this sequence. Using the positive kernel map $\phi(\vect{x}) = \operatorname{ELU}(\vect{x}) + 1 + \epsilon$ ($\epsilon = 10^{-4}$)~\cite{katharopoulos2020transformers} and validity mask $m_\tau = \mathbb{I}[\text{id}_\tau \neq 0]$ keeps denominators positive and padded slots masked:
\begin{equation}
\begin{aligned}
\vect{q}_\tau^{(h)} &= \phi\!\big(W_q^{(h)}\vect{x}_{\text{norm},\tau}\big), \quad
\vect{k}_\tau^{(h)} = m_\tau\,\phi\!\big(W_k^{(h)}\vect{x}_{\text{norm},\tau}\big), \\[4pt]
\mat{S}_\tau^{(h)} &= \operatorname{diag}\!\big(\vect{w}_\tau^{(h)}\big)\mat{S}_{\tau-1}^{(h)} + \vect{k}_\tau^{(h)}\big(\vect{v}_\tau^{(h)}\big)^\top,
\end{aligned}
\label{eq:rwkv_state}
\end{equation}
with normalized readout:
\begin{equation}
\begin{aligned}
\vect{z}_\tau^{(h)} &= \vect{w}_\tau^{(h)} \odot \vect{z}_{\tau-1}^{(h)} + \vect{k}_\tau^{(h)}, \\[4pt]
\vect{y}_\tau^{(h)} &= \frac{\big(\mat{S}_\tau^{(h)}\big)^\top \vect{q}_\tau^{(h)}}{\vect{q}_\tau^{(h)} \cdot \vect{z}_\tau^{(h)} + \epsilon},
\end{aligned}
\label{eq:rwkv_read}
\end{equation}
followed by receptance gating $\vect{z}_{\text{seq},\tau} = \sigma(W_r \vect{x}_{\text{norm},\tau}) \odot \operatorname{LN}(W_{\text{out}}[\vect{y}_\tau^{(1)} \| \dots \| \vect{y}_\tau^{(H)}])$. The final sequence representation $\vect{z}_{\text{seq}}$ is gathered at each node's last valid interaction index $l_u = \max(1, \sum_{\tau=1}^{L_{\text{eff}}} m_{u,\tau}) - 1$.

\subsubsection{Dual-Form Chunked Scan and Complexity}
To parallelize the scan on the GPU without quadratic full-sequence attention, we split the sequence into fixed-size chunks of length $K = \min(64, L_{\text{eff}})$, computing intra-chunk interactions as batched matrix multiplications while passing compact $D_h \times D_h$ states across chunks:
\begin{equation}
\begin{aligned}
\mat{A}_c^{(h)} &= \big(\mat{Q}_c^{(h)}(\mat{K}_c^{(h)})^\top\big) \odot \bm{\Gamma}_c^{(h)} \in \R^{K \times K}, \\[4pt]
\mat{Y}_c^{(h)} &= \mat{A}_c^{(h)}\mat{V}_c^{(h)} + \big(\mat{Q}_c^{(h)} \odot \bm{\lambda}_c^{(h)}\big)\mat{S}_{c-1}^{(h)},
\end{aligned}
\end{equation}
where $\Gamma_{c,ij}^{(h)} = \prod_{\tau=j+1}^i w_{c,\tau}^{(h)}$ for $i \ge j$ (and $0$ otherwise), and $\lambda_{c,i}^{(h)} = \prod_{\tau=1}^i w_{c,\tau}^{(h)}$ decays the incoming chunk state $\mat{S}_{c-1}^{(h)}$ to step $i$. Total complexity is $\mathcal{O}(L \cdot K)$ in time and memory: for short windows ($L \le 64$) it executes as a single causal block, while for long sequences ($L \gg K$) GPU memory scales linearly in $L$ without coarse event patching.

\subsection{Structural Attention and Time-Aware Co-Occurrence}
\label{sec:struct_cooc}

\subsubsection{Memory-Conditioned Neighborhood Cross-Attention}
To incorporate immediate neighborhood topology alongside sequence order, multi-head cross-attention queries node $u$'s 1-hop neighbors using target query $\vect{q}_u = \vect{p}_u + W_n\vect{x}_u$ and memory-conditioned neighbor representations $\vect{h}_i + \vect{p}_i$ ($i \in \mathcal{N}(u)$, padding masked). The output is $\vect{z}_{\text{struct}} = \operatorname{MHA}(\vect{q}_u, \vect{h}_i + \vect{p}_i, \vect{h}_i + \vect{p}_i)$.

\subsubsection{Time-Aware Pairwise Co-Occurrence}
Unweighted neighbor co-occurrence counts~\cite{yu2023dygformer} separate random negatives effectively, but assign equally high overlap to stale historical edges. For each non-ego neighbor $n_j \in \mathcal{N}^+(u)$, we compute its cross-neighborhood frequency vector $\vect{\eta}_j = [\operatorname{cnt}(n_j, \mathcal{N}(u)),\; \operatorname{cnt}(n_j, \mathcal{N}(v))]^\top$ via vectorized binary search in $\mathcal{O}(L \log L)$ time, and pair it with a multi-scale temporal descriptor:
\begin{equation}
\vect{\tau}_j = \big[\vect{t}_j \;\|\; \log(1 + \Delta t_j) \;\|\; \log\!\big(1 + \Delta t_j / \overline{\Delta t}\big)\big],
\end{equation}
where $\overline{\Delta t}$ is the mean valid elapsed time in the neighborhood so the relative term is scale-invariant across datasets. Two lightweight MLPs compute a temporal gate $a_j = \sigma(\operatorname{MLP}_{\text{mod}}(\vect{\tau}_j))$ and attention weight $\omega_j = \softmax_j(\operatorname{MLP}_{\text{attn}}(\vect{\tau}_j))$, producing:
\begin{equation}
\vect{z}_{\text{co}} = \sum_{n_j \in \mathcal{N}^+(u)} \omega_j \cdot \Big( a_j \odot \operatorname{MLP}_{\text{co}}\!\big(\log(\mathbf{1} + \vect{\eta}_j)\big) \Big) \in \R^D.
\end{equation}
Because $\operatorname{MLP}_{\text{mod}}$ and $\operatorname{MLP}_{\text{attn}}$ are unconstrained, the model can adapt to either recency-driven or periodic interaction patterns.

\subsubsection{Pair-Synchronized Co-Stream Dropout}
To discourage the encoder from over-relying on co-occurrence shortcuts during training, we drop the co-occurrence branch $\vect{z}_{\text{co}}$ with probability $p_{\text{co}} = 0.5$ identically for both endpoints of a candidate pair $(u, v)$ and re-normalize the fusion weights over the remaining three streams. At evaluation time, all four streams remain active.

\subsection{Adaptive Gate Fusion and Prediction Head}
\label{sec:fusion}

Conditioned on the normalized RWKV-6 summary, a learned router $\mat{W}_g \in \R^{4 \times D}$ computes data-dependent weights $\vect{g} = \softmax(\mat{W}_g \cdot \operatorname{LN}(\vect{z}_{\text{seq}}))$ over $\mathcal{B} = \{\text{seq}, \text{mem}, \text{struct}, \text{co}\}$:
\begin{equation}
\begin{aligned}
\vect{z}_u^{\text{fuse}} &= \sum_{i \in \mathcal{B}} g_i \cdot \operatorname{LN}(\vect{z}_i), \\[4pt]
\vect{z}_u(t) &= \operatorname{MLP}_{\text{out}}(\vect{z}_u^{\text{fuse}}) + \mat{W}_{\text{skip}}\vect{x}_u.
\end{aligned}
\end{equation}
Candidate link $(u, v, t)$ is scored by DyGLib's two-layer MLP head
\[
s(u, v, t) = \sigma(W_2\operatorname{ReLU}(W_1[\vect{z}_u(t)\,\|\,\vect{z}_v(t)] + \vect{b}_1) + b_2)
\]
with binary cross-entropy loss.

\subsection{Causal Past-Edge Training Objective}
\label{sec:curriculum}

Standard CTDG training pairs positive edges only with uniform random negatives ($\rho_{\text{hard}} = 0.0$), which leaves models poorly matched to Historical and Inductive negative evaluation~\cite{poursafaei2022edgebank,chen2025curnm}. To narrow this gap without leaking future interactions, we use a model-agnostic \emph{causal past-edge objective} with hard-negative ratio $\rho_{\text{hard}} = 0.5$. For each chronological mini-batch spanning $[t_{\text{batch\_start}}, t_{\text{batch\_end}}]$:
\begin{enumerate}[leftmargin=*,itemsep=1pt]
\item \textbf{Uniform Random Negatives ($50\%$):} Sampled uniformly over the training node pool.
\item \textbf{Source-Matched Past Neighbors ($25\%$):} For a positive edge $(u_i, v_i, t_i)$, sample $v'_i$ uniformly from $u_i$'s past training neighbors ($\tau < t_{\text{batch\_start}}$) not active in the current batch.
\item \textbf{Global Past Edges ($25\%$):} Sample pairs $(u'_i, v'_i)$ uniformly from all past training edges ($\tau < t_{\text{batch\_start}}$) inactive in the current batch.
\end{enumerate}
Active batch exclusions are checked via $\mathcal{O}(\log|\mathcal{E}_{\text{train}}|)$ binary search, and the sampler never accesses future training, validation, or test edges.


\section{Experimental Setup}
\label{sec:experiments}

All \method{} experiments (dynamic link prediction, dynamic node classification, matched baseline controls, component ablations, runtime/scaling profiling, and DeXposure interpretability) were executed on a single NVIDIA GeForce RTX~3090 GPU (24\,GB VRAM, CUDA~12.8, PyTorch~2.8.0) using one codebase across all datasets and tasks.

\subsection{Datasets}
We evaluate \method{} on 12 of the 13 datasets considered in the original DyGFormer study~\cite{yu2023dygformer}, excluding Flights. They cover social interactions, bipartite user--item streams, email logs, physical proximity, international trade, and legislative voting (Table~\ref{tab:datasets}). We evaluate dynamic node classification on the three labeled benchmarks (Wikipedia, Reddit, MOOC) and interpretability on the $12.58$M-event DeXposure DeFi network~\cite{wu2025dexposure} (Section~\ref{sec:interpretability}). Four benchmarks (CanParl, USLegis, UNTrade, UNVote) are coarse annual-snapshot graphs with $5{,}033\text{--}15{,}859$ simultaneous edges per timestamp, whereas the remaining eight are fine-grained asynchronous streams.

\begin{table*}[tbp]
\centering
\caption{Statistics of the twelve datasets~\cite{yu2023dygformer}. Asterisks ($^{\ast}$) mark coarse discrete-snapshot datasets with $>5{,}000$ simultaneous edges per unique timestamp.}
\label{tab:datasets}
\small
\resizebox{\textwidth}{!}{
\begin{tabular}{@{}llrrccrrr@{}}
\toprule
\textbf{Dataset} & \textbf{Domain} & \textbf{\#Nodes} & \textbf{\#Links} & \textbf{Feat.\ (N\&E)} & \textbf{Bipartite} & \textbf{Duration} & \textbf{Unique Steps} & \textbf{Avg.\ Edges/Step} \\
\midrule
Wikipedia    & Social      & 9,227  & 157,474   & N/A \& 172 & True  & 1 month       & 152,757   & 1.0 \\
Reddit       & Social      & 10,984 & 672,447   & N/A \& 172 & True  & 1 month       & 669,065   & 1.0 \\
MOOC         & Interaction & 7,144  & 411,749   & N/A \& 4   & True  & 17 months     & 345,600   & 1.2 \\
LastFM       & Interaction & 1,980  & 1,293,103 & N/A \& N/A & True  & 1 month       & 1,283,614 & 1.0 \\
Enron        & Social      & 184    & 125,235   & N/A \& N/A & False & 3 years       & 22,632    & 5.5 \\
SocialEvo    & Proximity   & 74     & 2,099,519 & N/A \& 2   & False & 8 months      & 565,932   & 3.7 \\
UCI          & Social      & 1,899  & 59,835    & N/A \& N/A & False & 196 days      & 58,911    & 1.0 \\
CanParl$^{\ast}$ & Politics  & 734    & 74,478    & N/A \& 1   & False & 14 years      & 14        & 5,320.0 \\
USLegis$^{\ast}$ & Politics  & 225    & 60,396    & N/A \& 1   & False & 12 congresses & 12        & 5,033.0 \\
UNTrade$^{\ast}$ & Economics & 255    & 507,497   & N/A \& 1   & False & 32 years      & 32        & 15,859.3 \\
UNVote$^{\ast}$  & Politics  & 201    & 1,035,742 & N/A \& 1   & False & 72 years      & 72        & 14,385.3 \\
Contacts     & Proximity   & 692    & 2,426,279 & N/A \& 1   & False & 1 month       & 8,064     & 300.9 \\
\bottomrule
\end{tabular}
}
\end{table*}

\subsection{Baselines and Implementation Details}
We compare \method{} against nine representative CTDG baselines (eight in Table~\ref{tab:baselines_summary}, plus TCL for node classification): JODIE~\cite{kumar2019jodie}, DyRep~\cite{trivedi2019dyrep}, TGN~\cite{rossi2020tgn}, TGAT~\cite{xu2020tgat}, CAWN~\cite{wang2021cawn}, TCL~\cite{wang2021tcl}, GraphMixer~\cite{cong2023graphmixer}, DyGFormer~\cite{yu2023dygformer}, and DyG-Mamba~\cite{li2024dygmamba}. Published baseline scores follow the unified DyGLib / DyG-Mamba evaluation protocol~\cite{yu2023dygformer,li2024dygmamba} ($70/15/15\%$ chronological splits).

Across all datasets, \method{} uses $D=128$, $H=8$ ($D_h=16$), $2$ RWKV-6 layers, chunk size $K=\min(64, L)$, Adam ($\text{lr}=10^{-4}$), identical train/evaluation batch sizes, and validation-AP checkpointing on random negatives; per-dataset sequence lengths, batch sizes, epoch budgets, and peak GPU memory are listed in \appref{app:hyperparameters} (Table~\ref{tab:hyperparams_app}). Following DyGLib~\cite{yu2023dygformer} and mini-batch memory architectures~\cite{rossi2020tgn}, memory updates occur per chronological mini-batch with last-event deduplication per node. Main link-prediction results report 3-seed $\text{Mean}\pm\text{Std}$ Test AP under Historical and Inductive NS, while Random-NS, matched baseline controls, recency baselines, and complete ROC-AUC / new-node metrics appear in \appref{app:supp_empirical}.

\begin{table*}[tbp]
\centering
\caption{Summary of baseline architectures and sequence-encoder complexity compared to \method{}. Here $L$ is the sampled neighbor history length, $p$ is DyGFormer's patch size, $W$ is the number of anonymous walks in CAWN, and $K{=}\min(64, L)$ is \method{}'s scan chunk size.}
\label{tab:baselines_summary}
\small
\resizebox{\textwidth}{!}{
\begin{tabular}{@{}llcllc@{}}
\toprule
\textbf{Method} & \textbf{Paradigm} & \textbf{Node Memory} & \textbf{Core Mechanism} & \textbf{Time Encoding} & \textbf{Seq.\ Complexity} \\
\midrule
JODIE~\cite{kumar2019jodie}           & Memory-based    & 1D Vector & Coupled RNN                     & $\Delta t$ Linear & $\mathcal{O}(1)$ / event \\
DyRep~\cite{trivedi2019dyrep}         & Memory-based    & 1D Vector & Temporal Point Process + Attn   & Continuous        & $\mathcal{O}(L)$ \\
TGN~\cite{rossi2020tgn}               & Memory-based    & 1D Vector & Lazy Message Passing + GRU      & Continuous        & $\mathcal{O}(L)$ \\
TGAT~\cite{xu2020tgat}                & Attention-based & None      & Multi-Hop Temporal Attention    & Continuous        & $\mathcal{O}(L^k)$ ($k$-hop) \\
CAWN~\cite{wang2021cawn}              & Walk-based      & None      & Causal Anonymous Walks          & Relative          & $\mathcal{O}(W\cdot L)$ \\
GraphMixer~\cite{cong2023graphmixer}  & Graph / MLP     & None      & Fixed-Time MLP-Mixer            & Fixed Cosine      & $\mathcal{O}(L)$ \\
DyGFormer~\cite{yu2023dygformer}      & Transformer     & None      & Patched Transformer + Co-occ    & Continuous        & $\mathcal{O}((L/p)^2)$ \\
DyG-Mamba~\cite{li2024dygmamba}       & SSM-based       & 1D Vector & Selective State Space           & $\Delta t$ Gate   & $\mathcal{O}(L)$ \\
\midrule
\textbf{\method{} (Ours)}             & \textbf{Linear Attn + MVHS} & \textbf{2D Matrix} & \textbf{Chunked RWKV-6 + MVHS + Time-Co} & \textbf{Continuous + Power-Law} & $\mathcal{O}(L \cdot K)$ \\
\bottomrule
\end{tabular}
}
\end{table*}

\section{Results and Analysis}
\label{sec:results}

\subsection{Dynamic Link Prediction}
\label{sec:main_results}

Table~\ref{tab:main_prediction} reports dynamic link prediction Test AP across the twelve datasets under Historical and Inductive negative sampling, following the standard two-block format of~\cite{yu2023dygformer,li2024dygmamba}.

\begin{table*}[tbp]
\centering
\caption{Dynamic link prediction Test AP (\%) across the twelve datasets under Historical and Inductive Negative Sampling. Best scores per dataset are highlighted in \textcolor{red}{\textbf{bold red}} and second-best in \textcolor{purple}{\underline{underlined purple}}. Published neural baselines are sourced from~\cite{yu2023dygformer,li2024dygmamba}. \method{} reports 3-seed $\text{Mean}\pm\text{Std}$ using our causal past-edge training objective ($\rho_{\text{hard}}{=}0.5$); Random-NS, matched controls, recency baselines, and ROC-AUC / New-Node tables appear in \appref{app:supp_empirical}.}
\label{tab:main_prediction}
\resizebox{\textwidth}{!}{
\begin{tabular}{@{}l|cccccccccccc|c@{}}
\toprule
\multicolumn{14}{c}{\textbf{Historical Negative Sampling}} \\
\midrule
\textbf{Method} & \textbf{Wiki} & \textbf{Reddit} & \textbf{MOOC} & \textbf{LastFM} & \textbf{Enron} & \textbf{SocEvo} & \textbf{UCI} & \textbf{CanParl} & \textbf{USLegis} & \textbf{UNTrade} & \textbf{UNVote} & \textbf{Contact} & \textbf{Macro AP} \\
\midrule
JODIE & 83.01$\pm$0.66 & 80.03$\pm$0.36 & 78.94$\pm$1.25 & 74.35$\pm$3.81 & 69.85$\pm$2.70 & 87.44$\pm$6.78 & 75.24$\pm$5.80 & 51.79$\pm$0.63 & 51.71$\pm$5.76 & 61.39$\pm$1.83 & \textcolor{red}{\textbf{70.02$\pm$0.81}} & 95.31$\pm$2.13 & 73.26 \\
DyRep & 79.93$\pm$0.56 & 79.83$\pm$0.31 & 75.60$\pm$1.12 & 74.92$\pm$2.46 & 71.19$\pm$2.76 & 93.29$\pm$0.43 & 55.10$\pm$3.14 & 63.31$\pm$1.23 & 86.88$\pm$2.25 & 59.19$\pm$1.07 & 69.30$\pm$1.12 & 96.39$\pm$0.20 & 75.41 \\
TGN & 86.86$\pm$0.33 & 81.22$\pm$0.61 & 87.06$\pm$1.93 & 76.87$\pm$4.64 & 73.91$\pm$1.76 & 94.45$\pm$0.56 & 80.43$\pm$2.12 & 68.42$\pm$3.07 & 74.00$\pm$7.57 & 58.44$\pm$5.51 & \textcolor{purple}{\underline{69.37$\pm$3.93}} & 93.05$\pm$2.35 & 78.67 \\
TGAT & 87.38$\pm$0.22 & 79.55$\pm$0.20 & 82.19$\pm$0.62 & 71.59$\pm$0.24 & 64.07$\pm$1.05 & 95.01$\pm$0.44 & 68.27$\pm$1.37 & 67.13$\pm$0.84 & 62.14$\pm$6.60 & 55.74$\pm$0.91 & 52.96$\pm$2.14 & 96.05$\pm$0.52 & 73.51 \\
CAWN & 71.21$\pm$1.67 & 80.82$\pm$0.45 & 74.05$\pm$0.95 & 69.86$\pm$0.43 & 64.73$\pm$0.36 & 85.53$\pm$0.38 & 65.30$\pm$0.43 & 66.53$\pm$2.77 & 68.82$\pm$8.23 & 55.71$\pm$0.38 & 51.26$\pm$0.04 & 84.16$\pm$0.49 & 69.83 \\
GraphMixer & \textcolor{purple}{\underline{90.90$\pm$0.10}} & 78.44$\pm$0.18 & 77.77$\pm$0.92 & 72.47$\pm$0.49 & \textcolor{purple}{\underline{77.98$\pm$0.92}} & 94.93$\pm$0.31 & \textcolor{purple}{\underline{84.11$\pm$1.35}} & 74.34$\pm$0.87 & 81.65$\pm$1.02 & 57.05$\pm$1.22 & 51.20$\pm$1.60 & 93.36$\pm$0.41 & 77.85 \\
DyGFormer & 82.23$\pm$2.54 & \textcolor{purple}{\underline{81.57$\pm$0.67}} & 85.85$\pm$0.66 & 81.57$\pm$0.48 & 75.63$\pm$0.73 & \textcolor{purple}{\underline{97.38$\pm$0.14}} & 82.17$\pm$0.82 & \textcolor{purple}{\underline{97.00$\pm$0.31}} & 85.30$\pm$3.88 & 64.41$\pm$1.40 & 60.84$\pm$1.58 & 97.57$\pm$0.06 & 82.63 \\
DyG-Mamba & 82.12$\pm$1.22 & 81.16$\pm$0.11 & \textcolor{purple}{\underline{87.33$\pm$1.46}} & \textcolor{purple}{\underline{84.09$\pm$0.44}} & 77.41$\pm$1.13 & 96.59$\pm$0.28 & 82.95$\pm$2.24 & \textcolor{red}{\textbf{97.22$\pm$0.29}} & \textcolor{red}{\textbf{88.83$\pm$0.34}} & \textcolor{purple}{\underline{65.19$\pm$0.19}} & 59.51$\pm$3.08 & \textcolor{purple}{\underline{97.80$\pm$0.14}} & \textcolor{purple}{\underline{83.35}} \\
\midrule
\textbf{\method{} (Ours)} & \textcolor{red}{\textbf{95.87$\pm$0.04}} & \textcolor{red}{\textbf{90.16$\pm$0.19}} & \textcolor{red}{\textbf{96.73$\pm$0.38}} & \textcolor{red}{\textbf{91.44$\pm$0.32}} & \textcolor{red}{\textbf{86.72$\pm$0.51}} & \textcolor{red}{\textbf{99.29$\pm$0.05}} & \textcolor{red}{\textbf{92.42$\pm$1.86}} & 68.01$\pm$7.46 & \textcolor{purple}{\underline{88.79$\pm$0.92}} & \textcolor{red}{\textbf{79.35$\pm$2.87}} & 58.55$\pm$4.41 & \textcolor{red}{\textbf{98.71$\pm$0.08}} & \textcolor{red}{\textbf{87.17}} \\
\midrule\midrule
\multicolumn{14}{c}{\textbf{Inductive Negative Sampling}} \\
\midrule
\textbf{Method} & \textbf{Wiki} & \textbf{Reddit} & \textbf{MOOC} & \textbf{LastFM} & \textbf{Enron} & \textbf{SocEvo} & \textbf{UCI} & \textbf{CanParl} & \textbf{USLegis} & \textbf{UNTrade} & \textbf{UNVote} & \textbf{Contact} & \textbf{Macro AP} \\
\midrule
JODIE & 75.65$\pm$0.79 & 86.98$\pm$0.16 & 65.23$\pm$2.19 & 62.67$\pm$4.49 & 68.96$\pm$0.98 & 89.82$\pm$4.11 & 65.99$\pm$1.40 & 48.42$\pm$0.66 & 50.27$\pm$5.13 & 60.42$\pm$1.48 & \textcolor{red}{\textbf{67.79$\pm$1.46}} & 93.43$\pm$1.78 & 69.64 \\
DyRep & 70.21$\pm$1.58 & 86.30$\pm$0.26 & 61.66$\pm$0.95 & 64.41$\pm$2.70 & 67.79$\pm$1.53 & 93.28$\pm$0.48 & 54.79$\pm$1.76 & 58.61$\pm$0.86 & \textcolor{purple}{\underline{83.44$\pm$1.16}} & 60.19$\pm$1.24 & 67.53$\pm$1.98 & 94.18$\pm$0.10 & 71.87 \\
TGN & 85.62$\pm$0.44 & 88.10$\pm$0.24 & 77.50$\pm$2.91 & 65.95$\pm$5.98 & 70.89$\pm$2.72 & 95.13$\pm$0.56 & 70.94$\pm$0.71 & 65.34$\pm$2.87 & 67.57$\pm$6.47 & 61.04$\pm$6.01 & \textcolor{purple}{\underline{67.63$\pm$2.67}} & 90.18$\pm$3.28 & 75.49 \\
TGAT & 87.00$\pm$0.16 & 89.59$\pm$0.24 & 75.95$\pm$0.64 & 71.13$\pm$0.17 & 63.94$\pm$1.36 & 94.84$\pm$0.44 & 68.67$\pm$0.84 & 68.82$\pm$1.21 & 61.91$\pm$5.82 & 60.61$\pm$1.24 & 52.89$\pm$1.61 & 94.35$\pm$0.48 & 74.14 \\
CAWN & 74.06$\pm$2.62 & 91.67$\pm$0.24 & 73.51$\pm$0.94 & 67.48$\pm$0.77 & 75.15$\pm$0.58 & 88.32$\pm$0.27 & 64.61$\pm$0.48 & 67.75$\pm$1.00 & 65.81$\pm$8.52 & \textcolor{purple}{\underline{62.54$\pm$0.67}} & 52.19$\pm$0.34 & 89.31$\pm$0.27 & 72.70 \\
GraphMixer & \textcolor{purple}{\underline{88.59$\pm$0.17}} & 85.26$\pm$0.11 & 74.27$\pm$0.92 & 68.12$\pm$0.33 & 75.01$\pm$0.79 & 94.72$\pm$0.33 & \textcolor{purple}{\underline{80.10$\pm$0.51}} & 69.48$\pm$0.63 & 79.63$\pm$0.84 & 60.15$\pm$1.29 & 51.60$\pm$0.73 & 90.87$\pm$0.35 & 76.48 \\
DyGFormer & 78.29$\pm$5.38 & 91.11$\pm$0.40 & \textcolor{purple}{\underline{81.24$\pm$0.69}} & 73.97$\pm$0.50 & 77.41$\pm$0.89 & \textcolor{purple}{\underline{97.68$\pm$0.10}} & 72.25$\pm$1.71 & \textcolor{purple}{\underline{95.44$\pm$0.57}} & 81.25$\pm$3.62 & 55.79$\pm$1.02 & 51.91$\pm$0.84 & \textcolor{purple}{\underline{94.75$\pm$0.28}} & 79.26 \\
DyG-Mamba & 84.64$\pm$0.77 & \textcolor{purple}{\underline{91.89$\pm$0.42}} & 81.15$\pm$1.25 & \textcolor{purple}{\underline{74.76$\pm$0.40}} & \textcolor{purple}{\underline{79.90$\pm$0.90}} & 96.91$\pm$0.24 & 73.71$\pm$3.88 & \textcolor{red}{\textbf{96.58$\pm$0.79}} & \textcolor{red}{\textbf{85.03$\pm$0.69}} & 61.88$\pm$1.46 & 57.63$\pm$1.15 & 94.57$\pm$0.22 & \textcolor{purple}{\underline{81.55}} \\
\midrule
\textbf{\method{} (Ours)} & \textcolor{red}{\textbf{93.28$\pm$0.76}} & \textcolor{red}{\textbf{92.27$\pm$0.47}} & \textcolor{red}{\textbf{92.26$\pm$1.81}} & \textcolor{red}{\textbf{79.10$\pm$2.08}} & \textcolor{red}{\textbf{83.85$\pm$0.39}} & \textcolor{red}{\textbf{99.34$\pm$0.04}} & \textcolor{red}{\textbf{86.34$\pm$1.75}} & 67.16$\pm$4.95 & 81.36$\pm$0.61 & \textcolor{red}{\textbf{79.66$\pm$1.85}} & 55.26$\pm$1.32 & \textcolor{red}{\textbf{96.90$\pm$0.21}} & \textcolor{red}{\textbf{83.90}} \\
\bottomrule
\end{tabular}
}
\end{table*}

Across all twelve benchmarks, \method{} has the highest Macro AP under both Historical NS ($87.17\%$ vs.\ $83.35\%$ for DyG-Mamba and $82.63\%$ for DyGFormer) and Inductive NS ($83.90\%$ vs.\ $81.55\%$ and $79.26\%$). Under Historical NS, \method{} outperforms all eight baselines on 9 of 12 datasets. Its margins over the strongest baseline on each dataset include MOOC $+9.40$, Enron $+8.74$, Reddit $+8.59$, UCI $+8.31$, LastFM $+7.35$, Wikipedia $+4.97$, and UNTrade $+14.16$ AP points, and it closely matches DyG-Mamba on USLegis ($88.79\%$ vs.\ $88.83\%$). Under Inductive NS, \method{} likewise leads on 9 of 12 datasets. Exact two-sided Wilcoxon signed-rank tests across the twelve datasets (Table~\ref{tab:wilcoxon_app}) give $p=0.0342$ vs.\ DyGFormer and $p=0.0015$ vs.\ GraphMixer under Inductive NS. Under Historical NS, they give $p=0.0034$ vs.\ GraphMixer and $p=0.0640$ vs.\ DyGFormer, so the Historical difference from DyGFormer is not significant at the $0.05$ level.

Table~\ref{tab:main_prediction} trains \method{} with our causal past-edge objective ($\rho_{\text{hard}}=0.5$), whereas published baselines use uniform random negatives. We therefore re-train DyGFormer and GraphMixer under matched objectives in \appref{app:supp_empirical} (Table~\ref{tab:matched_2x2}). The causal objective improves hard-negative AP for all three architectures. Under matched training, \method{} stays ahead of both controls on UCI: $86.34\%$ Ind / $92.42\%$ Hist AP, against $82.40\%$ / $88.73\%$ for GraphMixer and $+11.12$ Ind / $+7.43$ Hist AP over matched DyGFormer. On Wikipedia it leads on Historical AP ($95.87\%$ vs.\ $94.63\%$ for GraphMixer) but not on Inductive AP, where matched DyGFormer is higher ($93.84\%$ vs.\ $93.28\%$). Under Random NS, \method{} reaches $83.76\%$ Macro AP ($84.78\%$ with random-only training), below DyG-Mamba ($89.38\%$) and DyGFormer ($87.54\%$) (Table~\ref{tab:protoA_full}). Complete Random-NS results, non-parametric recency controls (which \method{} outperforms on 9/12 Historical and 11/12 Inductive datasets; exact Wilcoxon $p=0.0923$ and $p=0.0068$, respectively), and ROC-AUC / unseen New-Node tables are in \appref{app:supp_empirical} (Tables~\ref{tab:protoA_full}--\ref{tab:auc_full}).

\subsubsection{Performance on Coarse Snapshot Graphs}
\label{sec:regime_analysis}
Table~\ref{tab:main_prediction} also shows two failure cases on coarse annual-snapshot graphs (Table~\ref{tab:datasets}). On UNVote ($14{,}385$ simultaneous edges/step across $201$ nations), \method{} reaches only $58.55\%$ Hist / $55.26\%$ Ind AP. We attribute this to two factors: near-clique saturation flattens co-occurrence counts, and per-batch last-event deduplication discards most simultaneous votes per node. On CanParl ($14$ annual sessions, $5{,}320$ edges/step), \method{} trails patched long-horizon DyGFormer and DyG-Mamba, which aggregate $L=2048$ histories. A likely cause is that \method{}'s $L=256$ window truncates session-wide co-voting coalitions.

\subsection{Dynamic Node Classification}
\label{sec:node_classification}

Following the standard DyGLib frozen-backbone protocol~\cite{yu2023dygformer,li2024dygmamba}, we freeze the pretrained link-prediction backbone and train a two-layer MLP classifier with unweighted binary cross-entropy loss over five random seeds using validation ROC-AUC early stopping (no end-to-end backbone fine-tuning). Table~\ref{tab:node_classification} compares \method{} against nine published baselines on Wikipedia and Reddit and reports \method{} on MOOC, where the published source gives no baseline scores.

\begin{table}[tbp]
\centering
\caption{Dynamic node classification Test ROC-AUC (\%) across Wikipedia, Reddit, and MOOC under the standard frozen-backbone DyGLib protocol. Best scores per dataset are in \textcolor{red}{\textbf{bold red}} and second-best in \textcolor{purple}{\underline{underlined purple}}. Published baselines are sourced from~\cite{li2024dygmamba} (MOOC not reported, denoted ``--''); \method{} reports 5-seed $\text{Mean}\pm\text{Std}$.}
\label{tab:node_classification}
\small
\resizebox{\columnwidth}{!}{
\begin{tabular}{@{}l|ccc@{}}
\toprule
\textbf{Method} & \textbf{Wikipedia} & \textbf{Reddit} & \textbf{MOOC} \\
\midrule
JODIE~\cite{kumar2019jodie}           & \textcolor{red}{\textbf{88.99$\pm$1.05}} & 60.37$\pm$2.58 & -- \\
DyRep~\cite{trivedi2019dyrep}         & 86.39$\pm$0.98 & 63.72$\pm$1.32 & -- \\
TGAT~\cite{xu2020tgat}                & 84.09$\pm$1.27 & \textcolor{purple}{\underline{70.04$\pm$1.09}} & -- \\
TGN~\cite{rossi2020tgn}               & 86.38$\pm$2.34 & 63.27$\pm$0.90 & -- \\
CAWN~\cite{wang2021cawn}              & 84.88$\pm$1.33 & 66.34$\pm$1.78 & -- \\
TCL~\cite{wang2021tcl}                & 77.83$\pm$2.13 & 68.87$\pm$2.15 & -- \\
GraphMixer~\cite{cong2023graphmixer}  & 86.80$\pm$0.79 & 64.22$\pm$3.32 & -- \\
DyGFormer~\cite{yu2023dygformer}      & 87.44$\pm$1.08 & 68.00$\pm$1.74 & -- \\
DyG-Mamba~\cite{li2024dygmamba}       & \textcolor{purple}{\underline{88.58$\pm$0.92}} & \textcolor{red}{\textbf{70.79$\pm$1.97}} & -- \\
\midrule
\textbf{\method{} (Ours)}             & 86.39$\pm$0.49 & 63.60$\pm$0.57 & 74.76$\pm$0.34 \\
\bottomrule
\end{tabular}
}
\end{table}

Under frozen-backbone probing without task-specific fine-tuning, \method{} trails the strongest baselines on node classification. On Wikipedia it reaches $86.39\pm 0.49\%$, below the best baseline (JODIE, $88.99\pm 1.05\%$), level with DyRep and TGN, and above TCL, TGAT, and CAWN. On Reddit it scores $63.60\pm 0.57\%$ (with 5-seed standard deviation $\le 0.57\%$), below DyG-Mamba ($70.79\pm 1.97\%$) and above JODIE and TGN, while MOOC yields $74.76\pm 0.34\%$ ROC-AUC. Compared against a random-only pretrained \method{} backbone ($84.66\%$ Wikipedia, $61.10\%$ Reddit, $72.06\%$ MOOC), causal past-edge pretraining improves downstream frozen-backbone node classification by $+1.73$ to $+2.70$ ROC-AUC points across all three datasets.

\subsection{Component Ablation Study}
\label{sec:ablation}

Table~\ref{tab:ablation} isolates each architectural and training component of \method{} on UCI and Wikipedia across all three negative sampling strategies.

\begin{table*}[tbp]
\centering
\caption{Component ablation study of \method{} on UCI and Wikipedia across all three negative sampling strategies (Test AP, \%). Full \method{} and w/o Causal Curriculum report 3-seed means; individual architectural ablations run under identical schedules ($L{=}32, B{=}200$, Seed~0).}
\label{tab:ablation}
\small
\begin{tabular}{@{}l|ccc|ccc@{}}
\toprule
& \multicolumn{3}{c|}{\textbf{UCI (Test AP, \%)}} & \multicolumn{3}{c}{\textbf{Wikipedia (Test AP, \%)}} \\
\cmidrule(lr){2-4} \cmidrule(lr){5-7}
\textbf{Variant} & \textbf{Random} & \textbf{Inductive} & \textbf{Historical} & \textbf{Random} & \textbf{Inductive} & \textbf{Historical} \\
\midrule
\textbf{Full \method{} (Ours)}                    & 94.54 & 86.34 & 92.42 & 98.55 & 93.28 & 95.87 \\
\midrule
w/o Co-Occurrence                                 & 80.70 & 72.64 & 74.59 & 95.36 & 92.55 & 92.80 \\
w/o Time-Aware Co-occ (static counts)             & 89.71 & 72.68 & 78.08 & 98.65 & 93.06 & 93.31 \\
w/o Co-Stream Dropout ($p_{\text{co}}=0$)         & 93.28 & 84.22 & 90.94 & 98.78 & 92.78 & 95.69 \\
1D Vector Memory (flat state)                     & 94.13 & 83.86 & 90.21 & 98.41 & 93.21 & 95.61 \\
w/o Power-Law Decay (exponential $\Delta t$)      & 93.37 & 83.94 & 90.21 & 98.48 & 93.82 & 96.18 \\
GRU Temporal Scanner                              & 94.53 & 86.86 & 92.75 & 98.55 & 93.23 & 95.95 \\
w/o Structural Cross-Attention                    & 95.41 & 87.93 & 93.62 & 98.43 & 93.41 & 96.00 \\
w/o Matrix Memory                                 & 95.78 & 87.93 & 94.21 & 98.34 & 93.81 & 96.12 \\
\midrule
w/o Causal Curriculum ($\rho_{\text{hard}}=0.0$)  & 96.73 & 81.02 & 88.48 & 99.25 & 72.83 & 85.73 \\
\bottomrule
\end{tabular}
\end{table*}

Table~\ref{tab:ablation} shows two main patterns. First, \emph{time-aware co-occurrence and the causal objective account for the largest accuracy differences}. Removing co-occurrence drops UCI by up to $17.8$ Historical AP points, and replacing time-aware modulation with static counts drops UCI Inductive/Historical AP by $13.7/14.3$ points (and Wikipedia Historical AP by $2.6$ points). Removing the causal curriculum lowers Wikipedia Inductive AP by $20.5$ points. Co-stream dropout has a smaller effect: without it, UCI Inductive/Historical AP is $84.22/90.94\%$, against $86.34/92.42\%$ for the full model. Second, \emph{2D MVHS scores above flat 1D vector memory} on UCI ($86.34/92.42\%$ vs.\ $83.86/90.21\%$ Ind/Hist) and is nearly tied with it on Wikipedia ($93.28/95.87\%$ vs.\ $93.21/95.61\%$). On short-horizon ($L=32$) benchmarks with heavy neighbor overlap, removing persistent memory performs comparably to the full model once early-stopping variance is considered. The single-seed variant without matrix memory even scores slightly higher on Inductive and Historical AP (e.g., $87.93\%$ vs.\ $86.34\pm 1.75\%$ UCI Inductive AP). On these short streams, time-aware co-occurrence and the sequence encoder carry the main predictive load (a GRU scanner performs on par with RWKV-6 at $L=32$), while MVHS provides multi-role representation structure and SVD interpretability (Section~\ref{sec:interpretability}).

\subsection{Efficiency Profiling and Sequence-Length Scaling}
\label{sec:efficiency}

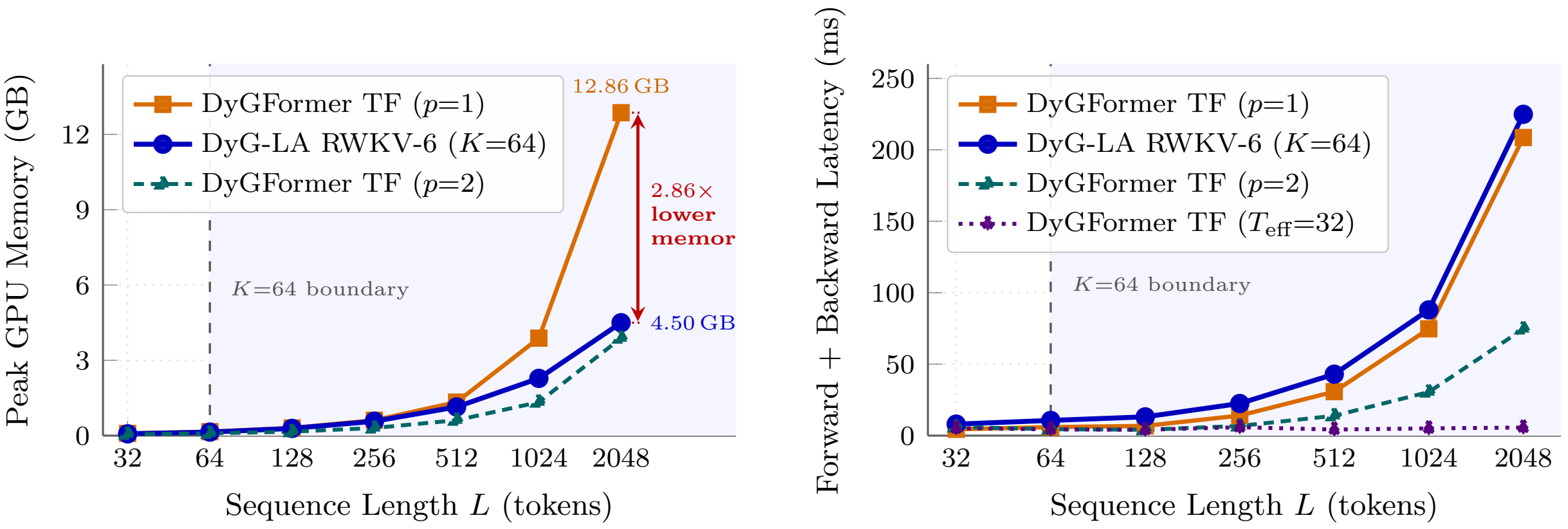
\begin{figure*}[tbp]
\centering
\begin{subfigure}[b]{0.49\textwidth}
\centering
\begin{tikzpicture}
\begin{axis}[
    width=\linewidth,
    height=5.4cm,
    xlabel={Sequence Length $L$ (tokens)},
    ylabel={Peak GPU Memory (GB)},
    xmode=log,
    log basis x=2,
    xmin=26, xmax=5400,
    xtick={32,64,128,256,512,1024,2048},
    xticklabels={32,64,128,256,512,1024,2048},
    ymin=0, ymax=14.8,
    ytick={0,3,6,9,12},
    ymajorgrids=true,
    xmajorgrids=true,
    grid style={dotted, gray!35},
    axis line style={gray!75!black, line width=0.6pt},
    tick style={gray!75!black},
    label style={font=\footnotesize},
    tick label style={font=\scriptsize},
    legend pos=north west,
    legend cell align={left},
    legend style={font=\scriptsize, fill=white, fill opacity=0.92, text opacity=1, draw=gray!45, rounded corners=1.5pt, inner sep=2.5pt},
    axis lines*=left,
]
\fill[blue!4] (axis cs:64,0) rectangle (axis cs:5400,14.8);
\draw[dashed, gray!70!black, line width=0.65pt] (axis cs:64,0) -- (axis cs:64,14.8);
\node[font=\tiny, text=gray!65!black, anchor=west] at (axis cs:68,5.8) {$K{=}64$ boundary};

\addplot[color=orange!85!black, mark=square*, line width=1.25pt, mark size=1.9pt] coordinates {
    (32,0.0891) (64,0.1578) (128,0.3043) (256,0.6125) (512,1.3346) (1024,3.8828) (2048,12.8643)
};
\addplot[color=blue!75!black, mark=*, line width=1.45pt, mark size=2.1pt] coordinates {
    (32,0.0712) (64,0.1401) (128,0.2867) (256,0.5718) (512,1.1422) (1024,2.2809) (2048,4.4977)
};
\addplot[color=teal!80!black, mark=triangle*, densely dashed, line width=1.15pt, mark size=2.1pt] coordinates {
    (32,0.0555) (64,0.0891) (128,0.1578) (256,0.3043) (512,0.6135) (1024,1.3336) (2048,3.8828)
};
\legend{DyGFormer TF ($p{=}1$), \method{} RWKV-6 ($K{=}64$), DyGFormer TF ($p{=}2$)}

\draw[densely dotted, red!70!black, line width=0.6pt] (axis cs:2048,12.8643) -- (axis cs:2440,12.8643);
\draw[densely dotted, red!70!black, line width=0.6pt] (axis cs:2048,4.4977) -- (axis cs:2440,4.4977);
\draw[<->, >=stealth, red!75!black, line width=0.9pt] (axis cs:2360,4.55) -- (axis cs:2360,12.81);
\node[font=\tiny\bfseries, text=red!75!black, anchor=west, align=left, inner sep=1.5pt] at (axis cs:2500,8.75) {$2.86\times$\\lower\\memory};
\node[font=\tiny, text=orange!80!black, anchor=south] at (axis cs:2048,13.15) {12.86\,GB};
\node[font=\tiny, text=blue!75!black, anchor=west, inner sep=1.5pt] at (axis cs:2500,4.50) {4.50\,GB};
\end{axis}
\end{tikzpicture}
\caption{Peak GPU Memory vs.\ Sequence Length $L$}
\label{fig:scaling_vram}
\end{subfigure}
\hfill
\begin{subfigure}[b]{0.49\textwidth}
\centering
\begin{tikzpicture}
\begin{axis}[
    width=\linewidth,
    height=5.4cm,
    xlabel={Sequence Length $L$ (tokens)},
    ylabel={Forward + Backward Latency (ms)},
    xmode=log,
    log basis x=2,
    xmin=26, xmax=2700,
    xtick={32,64,128,256,512,1024,2048},
    xticklabels={32,64,128,256,512,1024,2048},
    ymin=0, ymax=260,
    ytick={0,50,100,150,200,250},
    ymajorgrids=true,
    xmajorgrids=true,
    grid style={dotted, gray!35},
    axis line style={gray!75!black, line width=0.6pt},
    tick style={gray!75!black},
    label style={font=\footnotesize},
    tick label style={font=\scriptsize},
    legend pos=north west,
    legend cell align={left},
    legend style={font=\scriptsize, fill=white, fill opacity=0.92, text opacity=1, draw=gray!45, rounded corners=1.5pt, inner sep=2.5pt},
    axis lines*=left,
]
\fill[blue!4] (axis cs:64,0) rectangle (axis cs:2700,260);
\draw[dashed, gray!70!black, line width=0.65pt] (axis cs:64,0) -- (axis cs:64,260);
\node[font=\tiny, text=gray!65!black, anchor=west] at (axis cs:68,105) {$K{=}64$ boundary};

\addplot[color=orange!85!black, mark=square*, line width=1.25pt, mark size=1.9pt] coordinates {
    (32,4.42) (64,5.95) (128,6.81) (256,14.02) (512,30.77) (1024,74.74) (2048,208.61)
};
\addplot[color=blue!75!black, mark=*, line width=1.45pt, mark size=2.1pt] coordinates {
    (32,8.05) (64,10.63) (128,13.13) (256,22.47) (512,43.00) (1024,88.00) (2048,224.87)
};
\addplot[color=teal!80!black, mark=triangle*, densely dashed, line width=1.15pt, mark size=2.1pt] coordinates {
    (32,6.05) (64,4.49) (128,4.12) (256,6.77) (512,13.89) (1024,30.49) (2048,74.66)
};
\addplot[color=purple!75!black, mark=diamond*, dotted, line width=1.15pt, mark size=2.1pt] coordinates {
    (32,5.19) (64,4.37) (128,4.07) (256,5.88) (512,4.25) (1024,5.06) (2048,5.65)
};
\legend{DyGFormer TF ($p{=}1$), \method{} RWKV-6 ($K{=}64$), DyGFormer TF ($p{=}2$), DyGFormer TF ($T_{\text{eff}}{=}32$)}
\end{axis}
\end{tikzpicture}
\caption{Forward + Backward Latency vs.\ Sequence Length $L$}
\label{fig:scaling_time}
\end{subfigure}
\caption{Sequence-encoder memory and latency scaling on an NVIDIA RTX~3090 GPU ($B{=}64$, $K{=}64$, 2 layers; exact measurements in Table~\ref{tab:scaling_app}). (a)~In the linear scaling regime ($L > K$, shaded), the memory of \method{}'s $\mathcal{O}(L \cdot K)$ chunked scan grows linearly with $L$ ($0.14\,\text{GB}\to 4.50\,\text{GB}$ at $L{=}2048$) and is $2.86\times$ lower than that of full-resolution DyGFormer attention ($12.86\,\text{GB}$). (b)~The latency comparison shows the resolution--speed trade-off: \method{} preserves token-level granularity ($T{=}L$) at comparable latency to $p{=}1$ attention, whereas DyGFormer patching ($p{=}2$ or adaptive $p{=}L/32$) lowers encoder cost by compressing adjacent events into coarser tokens.}
\label{fig:cuda_scaling}
\end{figure*}

To compare runtime and memory under identical hardware conditions, we run \method{}, DyGFormer, and GraphMixer on the same NVIDIA RTX~3090 GPU. Table~\ref{tab:solo_timing} reports isolated 3-epoch median training time and peak GPU memory ($B=200, L=32$). Figure~\ref{fig:cuda_scaling} benchmarks the isolated 2-layer sequence encoders of \method{} (RWKV-6, $D=128, K=64$) and DyGFormer (official \texttt{TransformerEncoder}, attention dimension $200$) back-to-back across $L \in \{32,\dots,2048\}$ at $B=64$ in FP32 (exact values in Table~\ref{tab:scaling_app}).

\begin{table}[tbp]
\centering
\caption{Isolated 3-epoch median training runtime and peak GPU memory executed on the same NVIDIA RTX~3090 GPU (UCI and Wikipedia, $B{=}200, L{=}32$).}
\label{tab:solo_timing}
\small
\resizebox{\columnwidth}{!}{
\begin{tabular}{@{}llccc@{}}
\toprule
\textbf{Dataset} & \textbf{Model} & \textbf{Median s/ep} & \textbf{Speedup vs.\ DyGFormer} & \textbf{Peak Memory} \\
\midrule
\multirow{3}{*}{\textbf{UCI}}
& \textbf{\method{} (Ours)} & \textbf{10.60\,s} & \textbf{$2.66\times$} & 1.00\,GB \\
& GraphMixer                & 13.71\,s          & $2.05\times$          & \textbf{0.97\,GB} \\
& DyGFormer                 & 28.17\,s          & $1.00\times$          & 1.01\,GB \\
\midrule
\multirow{3}{*}{\textbf{Wikipedia}}
& GraphMixer                & \textbf{17.64\,s} & \textbf{$3.78\times$} & 1.20\,GB \\
& \textbf{\method{} (Ours)} & 23.83\,s          & $2.80\times$          & 1.20\,GB \\
& DyGFormer                 & 66.62\,s          & $1.00\times$          & \textbf{1.08\,GB} \\
\bottomrule
\end{tabular}
}
\end{table}

\method{} runs $2.66\times$ faster per epoch than DyGFormer on UCI ($10.60$\,s vs.\ $28.17$\,s) and $2.80\times$ faster on Wikipedia ($23.83$\,s vs.\ $66.62$\,s); GraphMixer is the fastest model on Wikipedia ($17.64$\,s). Peak GPU memory for \method{} stays within $0.95\text{--}2.34$\,GB on 11 of the twelve datasets ($4.39$\,GB on CanParl at $L=256$). Beyond the chunk boundary $K=64$ (Figure~\ref{fig:cuda_scaling}), \method{}'s encoder memory scales linearly with $L$. At $L=2048$, it uses $2.86\times$ less peak GPU memory than full-resolution DyGFormer ($p=1$; $4.50$\,GB vs.\ $12.86$\,GB) at comparable forward+backward latency ($224.9$\,ms vs.\ $208.6$\,ms). Patched DyGFormer ($p=2$ or adaptive $p=L/32$) instead reduces encoder cost by merging adjacent events into coarser tokens.

\section{Discussion}
\label{sec:discussion}

The matched link-prediction controls and the node-classification comparison separate training-objective effects from architectural effects. Pairing positive edges with causal past-edge negatives ($\rho_{\text{hard}}=0.5$) improves Historical and Inductive AP for every architecture in our matched $2\times 2$ controls (\appref{app:supp_empirical}) and improves downstream frozen-backbone node classification over random-only pretraining. When all three models use the causal training objective, \method{} achieves the highest AP on UCI and on Wikipedia under Random and Historical evaluation. DyGFormer achieves the highest Inductive AP on Wikipedia. Under random-only training, GraphMixer achieves the highest Historical and Inductive AP on Wikipedia (Table~\ref{tab:matched_2x2}).

The ablations and scaling profiles also clarify how the four branches complement one another. On repetitive short-horizon streams ($L=32$), time-aware pairwise co-occurrence carries most of the predictive gain, with a smaller contribution from pair-synchronized co-stream dropout. Chunked RWKV-6 scanning preserves single-event resolution and scales linearly in memory beyond $K=64$, which avoids the quadratic growth of unpatched self-attention. Replacing flat 1D state vectors with 2D MVHS matrices scores above 1D memory on UCI, is nearly tied with it on Wikipedia, and provides per-head singular spectra that reflect entity-level role diversity without post-hoc explainers.

\subsection{Limitations}
\label{sec:limitations}
Our evaluation identifies three limitations of the current model:
\begin{enumerate}[leftmargin=*,itemsep=2pt]
\item \textbf{Coarse Discrete-Snapshot Graphs:} On annual-snapshot benchmarks with thousands of simultaneous edges per timestamp (UNVote, CanParl), \method{} trails long-window patched models. We attribute this to per-batch last-event deduplication and the $L=256$ sequence window (Section~\ref{sec:regime_analysis}).
\item \textbf{Random-vs.-Hard Sampling Trade-Off:} In the matched controls, mixing causal past-edge negatives ($\rho_{\text{hard}}=0.5$) improves Inductive AP by $+2.78$ to $+21.04$ points and Historical AP by $+3.68$ to $+15.35$ points. The cost is a $-0.70$ to $-2.83$ point decrease in Random-NS AP (\appref{app:supp_empirical}, Table~\ref{tab:matched_2x2}).
\item \textbf{Short-Horizon Memory Marginality and Routing Concentration:} On short-horizon ($L=32$) benchmarks with dense neighbor repetition, memory-free windowing closely matches the full model, and unregularized top-1 MVHS routing concentrates DeXposure updates into 3 of 8 heads (Section~\ref{sec:interpretability}). Evaluating load-balanced MVHS on low-repetition benchmarks such as TGB-Seq~\cite{yi2025tgbseq} is a natural next step.
\end{enumerate}

\section{Interpretability Analysis: DeFi Case Study}
\label{sec:interpretability}

Expanding node memory from flat 1D vectors to multi-head matrices $\mat{M}_u \in \R^{H \times D_h \times D_h}$ allows direct inspection of learned node states via Singular Value Decomposition (SVD). Unlike post-hoc explainers that train an auxiliary model or perturb historical edges (which breaks continuous-time causality), we decompose each head's accumulated update matrix $\Delta\mat{M}_{u,\text{acc}}^{(h)} = \mat{M}_u^{(h)} - \operatorname{diag}(\vect{d}_{u,\text{cum}}^{(h)})$ directly. From its normalized singular values $p_k = \sigma_k / \sum_j \sigma_j$, we compute the spectral entropy $H(p) = -\sum_k p_k \log p_k$ and \emph{Effective Role Rank} $\mathcal{R}_{\text{eff}} = \exp(H(p))$, where $\mathcal{R}_{\text{eff}} \approx 1$ indicates a single-mode specialist and higher values reflect multi-mode activity.

\begin{figure*}[tbp]
  \centering
  \begin{subfigure}[b]{0.49\textwidth}
    \centering
    \includegraphics[width=\linewidth]{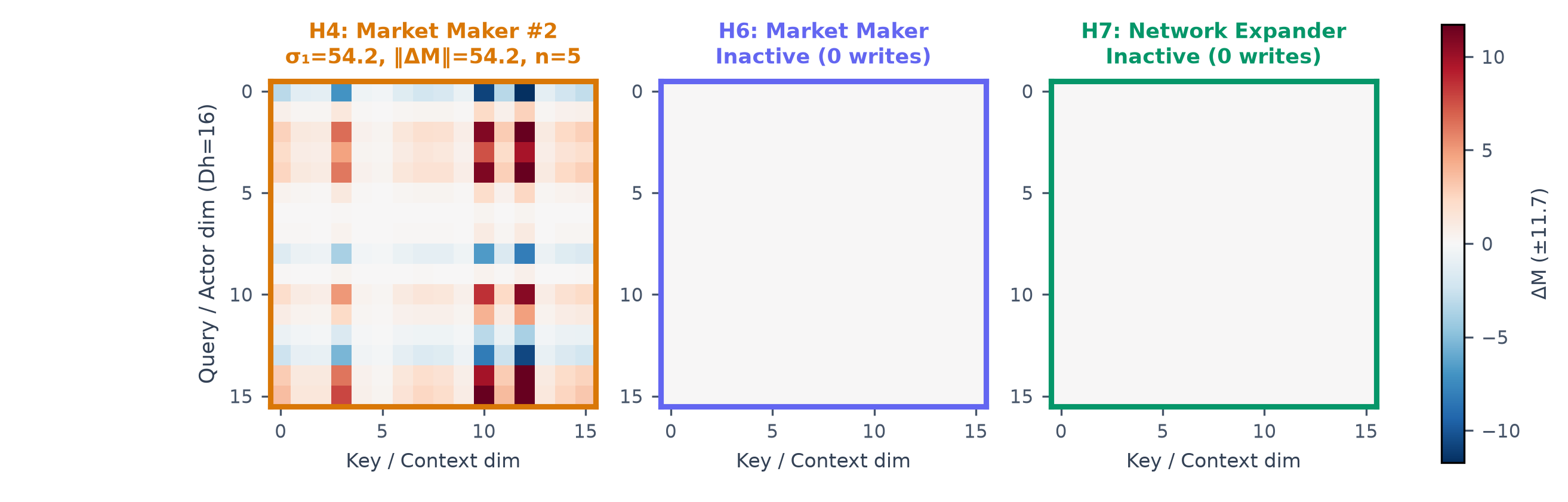}
    \caption{Specialist Entity (\texttt{Entity~12049}: H4 $\mathcal{R}_{\text{eff}}{=}1.18$, $p_1{=}97\%$)}
    \label{fig:spatial_role_specialist}
  \end{subfigure}
  \hfill
  \begin{subfigure}[b]{0.49\textwidth}
    \centering
    \includegraphics[width=\linewidth]{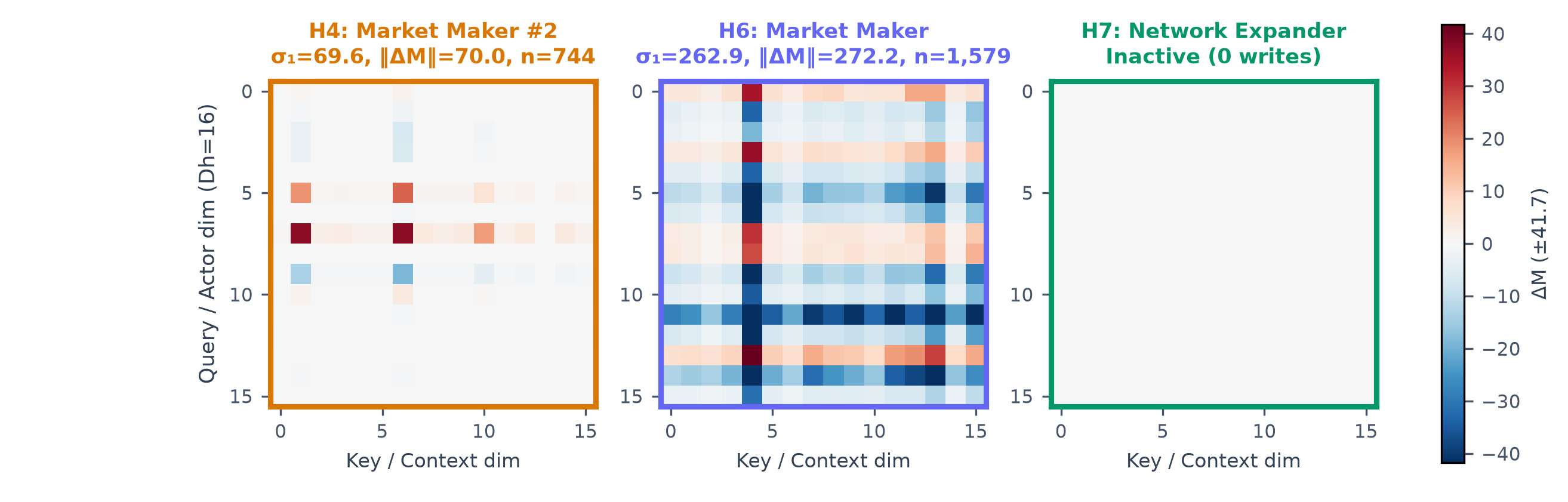}
    \caption{Multi-Role Protocol (\texttt{Entity~1632}: H4 $\mathcal{R}_{\text{eff}}{=}1.51$, H6 $\mathcal{R}_{\text{eff}}{=}2.76$)}
    \label{fig:spatial_role_generalist}
  \end{subfigure}

  \vspace{6pt}
  \begin{subfigure}[b]{0.92\textwidth}
    \centering
    \begin{tikzpicture}
    \begin{axis}[
        ybar,
        width=\linewidth,
        height=4.0cm,
        bar width=9pt,
        ylabel={Enrichment Ratio ($\times$ Pop.)},
        ymin=0, ymax=2.05,
        ytick={0, 0.5, 1.0, 1.5},
        symbolic x coords={EC, EI, ED, ER, CS},
        xtick=data,
        xticklabels={\texttt{EDGE\_CREATE}, \texttt{EXPOSURE\_INC}, \texttt{EXPOSURE\_DEC}, \texttt{EDGE\_REMOVE}, \texttt{COMP\_SHIFT}},
        xticklabel style={font=\scriptsize},
        yticklabel style={font=\scriptsize},
        ylabel style={font=\footnotesize},
        ymajorgrids=true,
        grid style={dotted, gray!40},
        axis lines*=left,
        enlarge x limits=0.14,
        legend style={at={(0.5,1.04)}, anchor=south, legend columns=3, font=\scriptsize, draw=gray!40, fill=white, rounded corners=1.5pt, /tikz/every even column/.append style={column sep=8pt}},
        nodes near coords,
        nodes near coords style={font=\tiny, yshift=1pt, fill=white, fill opacity=0.85, text opacity=1, inner sep=0.6pt},
        every node near coord/.append style={/pgf/number format/fixed, /pgf/number format/fixed zerofill, /pgf/number format/precision=2},
    ]
    \draw[dashed, gray!75!black, line width=0.7pt] ({rel axis cs:0,0}|-{axis cs:EC,1.0}) -- ({rel axis cs:1,0}|-{axis cs:EC,1.0});
    \addplot[fill=orange!80!black, draw=orange!60!black] coordinates {
        (EC,0.86) (EI,1.15) (ED,1.10) (ER,1.12) (CS,0.49)
    };
    \addplot[fill=blue!65!purple!80, draw=blue!55!purple] coordinates {
        (EC,0.84) (EI,1.20) (ED,1.10) (ER,1.12) (CS,0.63)
    };
    \addplot[fill=teal!80!black, draw=teal!60!black] coordinates {
        (EC,1.70) (EI,0.35) (ED,0.45) (ER,0.49) (CS,1.34)
    };
    \legend{H4: Market Maker \#2, H6: Market Maker, H7: Network Expander}
    \end{axis}
    \end{tikzpicture}
    \caption{Unsupervised mapping of the three active MVHS heads to the five engineered DeXposure event types (dashed line: $1.0\times$ population mean).}
    \label{fig:event_type_role_map}
  \end{subfigure}
  \caption{MVHS state interpretability on the $12.58$M-event DeXposure DeFi network~\cite{wu2025dexposure} ($D{=}128, H{=}8, D_h{=}16$). (a)~Single-head specialist (\texttt{Entity~12049}): writes concentrate in Head~4 with a near-rank-1 spectrum ($\mathcal{R}_{\text{eff}}{=}1.18$ in the $B{=}4096$ heatmap replay; $1.15$ under $B{=}2048$ evaluation, $p_1{=}97\%$, $n{=}5$). (b)~High-volume DeFi infrastructure protocol (\texttt{Entity~1632}, $2{,}323$ updates in the $B{=}4096$ replay): distributes multi-mode activity across Head~4 ($\mathcal{R}_{\text{eff}}{=}1.51$) and Head~6 ($\mathcal{R}_{\text{eff}}{=}2.76$, $p_1{=}69\%$). (c)~Five-event-type enrichment ratios ($B{=}2048$ evaluation across all $17{,}029$ entities) link active heads to DeFi event types without supervision (5 unused heads remain dormant under unregularized top-1 routing).}
  \label{fig:spatial_role_maps}
\end{figure*}

\subsection{Instance-Level Role Attribution on DeXposure (12.58M Events)}
\label{subsec:instance_role}

We analyze \method{}'s learned node states on a stream of $12{,}575{,}027$ events derived from successive weekly DeXposure snapshots~\cite{wu2025dexposure}. The stream covers $17{,}029$ entities and five relation types, with timestamps assigned within each week (\appref{app:dexposure_details}). The model uses $D=128, H=8, D_h=16, L=32, B=1024, \rho_{\text{hard}}=0.5$, and 2 training epochs.

Comparing the top-1 routed memory states against the five engineered DeXposure event types across all $17{,}029$ active entities shows unsupervised head specialization (Figure~\ref{fig:spatial_role_maps}). Head~7 concentrates on \texttt{EDGE\_CREATE} ($1.70\times$ population mean) and \texttt{COMPOSITION\_SHIFT} ($1.34\times$, ``Network Expander'', $2{,}071$ entities), whereas Heads~4 and~6 capture recurring liquidity and exposure adjustments (\texttt{EXPOSURE\_INCREASE} $1.15\text{--}1.20\times$ and \texttt{EDGE\_REMOVE} $1.12\times$, ``Market Maker''). Across the population ($B=2048$), single-head specialists ($N=3{,}481$) have a lower global Effective Role Rank on average ($\mathcal{R}_{\text{eff}} = 1.42 \pm 0.37$) than 3-head generalists ($N=125$, $\mathcal{R}_{\text{eff}} = 1.58 \pm 0.44$, reaching $2.89$ on multi-role entity \texttt{16676}). Figures~\ref{fig:spatial_role_specialist}--\ref{fig:spatial_role_generalist} illustrate this contrast on the $B=4096$ heatmap replay. Single-head specialist \texttt{Entity~12049} concentrates all writes in Head~4 with a near-rank-1 spectrum ($\mathcal{R}_{\text{eff}} = 1.18$, vs.\ $1.15$ at $B=2048$; $p_1 = 97\%$). In contrast, high-volume infrastructure protocol \texttt{Entity~1632} distributes multi-mode activity across Head~4 ($\mathcal{R}_{\text{eff}}=1.51$) and Head~6 ($\mathcal{R}_{\text{eff}}=2.76$, $p_1=69\%$).

Inspecting the full $H=8$ state tensor also reveals a practical routing limitation: updates concentrate into 3 of the 8 available heads (Heads~4, 6, and~7), and the remaining 5 heads stay unused. We attribute this to straight-through top-1 head selection running without an auxiliary load-balancing loss. Mixture-of-Experts load-balancing regularization~\cite{fedus2022switch} is therefore a candidate remedy when scaling MVHS to larger head counts.

\section{Conclusion and Future Work}
\label{sec:conclusion}

We introduced \method{}, a continuous-time dynamic graph model that pairs chunked RWKV-6 linear attention with multi-head Matrix-Valued Hidden States (MVHS), recency-weighted neighbor co-occurrence, and adaptive gate fusion, trained with a causal mix of random and past-edge negatives. Across twelve DyGLib benchmarks, \method{} outperforms eight published baselines trained with random negatives on 9 of 12 datasets under both Historical ($87.17\%$ Macro AP) and Inductive ($83.90\%$ Macro AP) evaluation. It stays ahead of matched baseline controls on UCI and on Wikipedia Historical evaluation, and it trains $2.66\text{--}2.80\times$ faster per epoch than DyGFormer with linear long-sequence memory scaling. Causal pretraining also improves frozen-backbone node classification over random-only pretraining, and on the $12.58$M-event DeXposure network the learned matrix states support direct SVD inspection of specialist and multi-role entities.

Future work will explore auxiliary load-balancing losses~\cite{fedus2022switch} to distribute top-1 MVHS routing across all $H$ heads, hierarchical aggregation for coarse annual-snapshot graphs (UNVote, CanParl), long-horizon evaluation on low-repetition benchmarks such as TGB-Seq~\cite{yi2025tgbseq}, and dynamic branch pruning~\cite{han2021dynamic} for low-latency streaming inference (\appref{app:future_directions}).

\section*{CRediT authorship contribution statement}
\textbf{Hayatullah Hassanpour:} Conceptualization, Methodology, Software, Formal analysis, Investigation, Data curation, Writing -- original draft, Visualization. \textbf{Josue Obregon:} Validation, Formal analysis, Resources, Writing -- review \& editing, Supervision, Project administration.

\section*{Funding}
This research did not receive any specific grant from funding agencies in the public, commercial, or not-for-profit sectors.

\section*{Declaration of competing interest}
The authors declare that they have no known competing financial interests or personal relationships that could have appeared to influence the work reported in this paper.

\section*{Data availability}
All datasets used in this study are publicly available: the twelve link-prediction datasets through DyGLib~\cite{yu2023dygformer,poursafaei2022edgebank}, and the DeXposure dataset through its original publication~\cite{wu2025dexposure}. The source code is available at \url{https://github.com/hayat711/DyG-LA}.

\section*{Declaration of generative AI and AI-assisted technologies in the manuscript preparation process}
During the preparation of this work, the authors used ChatGPT (OpenAI) and Claude (Anthropic) to check the implementation, to review the content and suggest corrections, and to improve the readability of the manuscript. After using these tools, the authors reviewed and edited the content as needed and take full responsibility for the content of the published article.

\appendix

\section{Per-Dataset Hyperparameters and Training Budgets}
\label{app:hyperparameters}

Table~\ref{tab:hyperparams_app} reports the per-dataset schedule used for \method{} across the twelve datasets on an NVIDIA RTX~3090 GPU. Across every dataset, \method{} uses hidden dimension $D=128$, $H=8$ MVHS heads ($D_h=16$), $2$ RWKV-6 layers, chunk size $K=\min(64, L)$, Adam ($\text{lr}=10^{-4}$), positive-orthant associative memory updates with power-law forgetting, multi-scale log-recency co-occurrence with pair-synchronized dropout ($p_{\text{co}}=0.5$), causal past-edge ratio $\rho_{\text{hard}}=0.5$, and identical train/evaluation batch size $B$. Matched DyGFormer and GraphMixer controls on UCI and Wikipedia use official DyGLib dataset configurations with a non-binding budget of $60$ epochs and patience $12$.

\begin{table*}[tbp]
\centering
\caption{Per-dataset sequence length $L$, scan chunk size $K$, batch size $B$, training budget (max epochs and early-stopping patience), and measured peak GPU memory for \method{} on NVIDIA RTX~3090.}
\label{tab:hyperparams_app}
\small
\begin{tabular}{@{}lccccc@{}}
\toprule
\textbf{Dataset} & \textbf{Seq.\ Length $L$} & \textbf{Chunk Size $K$} & \textbf{Batch Size $B$} & \textbf{Max Epochs (Patience)} & \textbf{Peak GPU Memory} \\
\midrule
Wikipedia & 32  & 32 & 200 & 30 (8) & 1.20\,GB \\
Reddit    & 64  & 64 & 200 & 15 (5) & 2.34\,GB \\
MOOC      & 64  & 64 & 200 & 15 (5) & 2.24\,GB \\
LastFM    & 64  & 64 & 200 & 10 (4) & 2.10\,GB \\
Enron     & 32  & 32 & 200 & 30 (8) & 0.95\,GB \\
SocialEvo & 64  & 64 & 200 &  5 (2) & 2.06\,GB \\
UCI       & 32  & 32 & 200 & 30 (8) & 1.00\,GB \\
CanParl   & 256 & 64 & 100 & 30 (8) & 4.39\,GB \\
USLegis   & 128 & 64 & 100 & 30 (8) & 2.18\,GB \\
UNTrade   & 64  & 64 & 200 & 10 (4) & 2.06\,GB \\
UNVote    & 64  & 64 & 200 & 10 (4) & 2.06\,GB \\
Contacts  & 32  & 32 & 200 &  5 (2) & 0.97\,GB \\
\bottomrule
\end{tabular}
\end{table*}

\section{Supporting Empirical Results: Random NS, Recency Controls, Matched $2\times 2$ Controls, and ROC-AUC / New-Node Metrics}
\label{app:supp_empirical}

This appendix reports three evaluations that complement the Historical and Inductive link-prediction results of the main paper:
\begin{enumerate}[leftmargin=*,itemsep=1pt]
\item \textbf{Random Negative Sampling and Non-Parametric Recency Controls (Table~\ref{tab:protoA_full}):} The upper block reports 12-dataset Test AP under Random NS for all eight published neural baselines and \method{}. Under Random NS, \method{} reaches $83.76\%$ Macro AP with causal training and $84.78\%$ with random-only training ($\rho_{\text{hard}}=0.0$, including $99.25\pm 0.02\%$ on Wikipedia and $99.26\%$ on Reddit), below DyG-Mamba ($89.38\%$) and DyGFormer ($87.54\%$). The lower block reports zero-parameter memorization and recency controls ($\text{EdgeBank}_{\text{tw}}$~\cite{poursafaei2022edgebank} and \texttt{LastSeenRecency}) across all three negative sampling strategies. \method{} surpasses \texttt{LastSeenRecency} on 9 of 12 Historical ($87.17\%$ vs.\ $81.85\%$) and 11 of 12 Inductive ($83.90\%$ vs.\ $71.59\%$) benchmarks.
\item \textbf{Matched $2\times 2$ Architecture-vs.-Curriculum Controls (Table~\ref{tab:matched_2x2}):} Retraining DyGFormer and GraphMixer on our RTX~3090 under \emph{both} uniform random-only ($\rho_{\text{hard}}=0.0$) and causal past-edge ($\rho_{\text{hard}}=0.5$) training separates architectural gains from curriculum gains on UCI and Wikipedia.
\item \textbf{Complete Test ROC-AUC and Unseen New-Node Metrics (Table~\ref{tab:auc_full}):} Reports 3-seed Transductive ROC-AUC across all three negative sampling strategies alongside unseen New-Node Test AP and ROC-AUC across all twelve benchmarks. In DyGLib's evaluation pipeline, the unseen-node test negative sampler is restricted to the unseen-node test split ($t > t_{\text{val}}$), where the observed edge set is empty so New-Node Historical and Inductive metrics coincide; we therefore report New-Node AP and ROC-AUC once per dataset.
\end{enumerate}

\begin{table*}[tbp]
\centering
\caption{Supporting 12-dataset Test AP (\%) complementing Table~\ref{tab:main_prediction}: (Top)~Random Negative Sampling across all eight published neural baselines~\cite{yu2023dygformer,li2024dygmamba} and \method{} (3-seed $\text{Mean}\pm\text{Std}$), with best scores in \textcolor{red}{\textbf{bold red}} and second-best in \textcolor{purple}{\underline{underlined purple}}. (Bottom)~Zero-parameter recency and memorization controls ($\text{EdgeBank}_{\text{tw}}$~\cite{poursafaei2022edgebank} and \texttt{LastSeenRecency}) across Random, Historical, and Inductive NS.}
\label{tab:protoA_full}
\renewcommand{\arraystretch}{0.95}
\resizebox{\textwidth}{!}{
\begin{tabular}{@{}l|cccccccccccc|c@{}}
\toprule
\multicolumn{14}{c}{\textbf{Random Negative Sampling (Neural Baselines vs.\ \method{})}} \\
\midrule
\textbf{Method} & \textbf{Wiki} & \textbf{Reddit} & \textbf{MOOC} & \textbf{LastFM} & \textbf{Enron} & \textbf{SocEvo} & \textbf{UCI} & \textbf{CanParl} & \textbf{USLegis} & \textbf{UNTrade} & \textbf{UNVote} & \textbf{Contact} & \textbf{Macro AP} \\
\midrule
JODIE & 96.50$\pm$0.14 & 98.31$\pm$0.14 & 80.23$\pm$2.44 & 70.85$\pm$2.13 & 84.77$\pm$0.30 & 89.89$\pm$0.55 & 89.43$\pm$1.09 & 69.26$\pm$0.31 & 75.05$\pm$1.52 & 64.94$\pm$0.31 & 63.91$\pm$0.81 & 95.31$\pm$1.33 & 81.54 \\
DyRep & 94.86$\pm$0.06 & 98.22$\pm$0.04 & 81.97$\pm$0.49 & 71.92$\pm$2.21 & 82.38$\pm$3.36 & 88.87$\pm$0.30 & 65.14$\pm$2.30 & 66.54$\pm$2.76 & \textcolor{purple}{\underline{75.34$\pm$0.39}} & 63.21$\pm$0.93 & 62.81$\pm$0.80 & 95.98$\pm$0.15 & 78.94 \\
TGN & 98.45$\pm$0.06 & 98.63$\pm$0.06 & \textcolor{purple}{\underline{89.15$\pm$1.60}} & 77.07$\pm$3.97 & 86.53$\pm$1.11 & 93.57$\pm$0.17 & 92.34$\pm$1.04 & 70.88$\pm$2.34 & \textcolor{red}{\textbf{75.99$\pm$0.58}} & 65.03$\pm$1.37 & \textcolor{red}{\textbf{65.72$\pm$2.17}} & 96.89$\pm$0.56 & 84.19 \\
TGAT & 96.94$\pm$0.06 & 98.52$\pm$0.02 & 85.84$\pm$0.15 & 73.42$\pm$0.21 & 71.12$\pm$0.97 & 93.16$\pm$0.17 & 79.63$\pm$0.70 & 70.73$\pm$0.72 & 68.52$\pm$3.16 & 61.47$\pm$0.18 & 52.21$\pm$0.98 & 96.28$\pm$0.09 & 78.99 \\
CAWN & 98.76$\pm$0.03 & 99.11$\pm$0.01 & 80.15$\pm$0.25 & 86.99$\pm$0.06 & 89.56$\pm$0.09 & 84.96$\pm$0.09 & 95.18$\pm$0.06 & 69.82$\pm$2.34 & 70.58$\pm$0.48 & 65.39$\pm$0.12 & 52.84$\pm$0.10 & 90.26$\pm$0.28 & 81.97 \\
GraphMixer & 97.25$\pm$0.03 & 97.31$\pm$0.01 & 82.78$\pm$0.15 & 75.61$\pm$0.24 & 82.25$\pm$0.16 & 93.37$\pm$0.07 & 93.25$\pm$0.57 & 77.04$\pm$0.46 & 70.74$\pm$1.02 & 62.61$\pm$0.27 & 52.11$\pm$0.16 & 91.92$\pm$0.03 & 81.35 \\
DyGFormer & \textcolor{purple}{\underline{99.03$\pm$0.02}} & \textcolor{purple}{\underline{99.22$\pm$0.01}} & 87.52$\pm$0.49 & \textcolor{purple}{\underline{93.00$\pm$0.12}} & \textcolor{purple}{\underline{92.47$\pm$0.12}} & \textcolor{purple}{\underline{94.73$\pm$0.01}} & \textcolor{purple}{\underline{95.79$\pm$0.17}} & \textcolor{purple}{\underline{97.36$\pm$0.45}} & 71.11$\pm$0.59 & \textcolor{purple}{\underline{66.46$\pm$1.29}} & 55.55$\pm$0.42 & \textcolor{purple}{\underline{98.29$\pm$0.01}} & \textcolor{purple}{\underline{87.54}} \\
DyG-Mamba & \textcolor{red}{\textbf{99.06$\pm$0.01}} & \textcolor{red}{\textbf{99.25$\pm$0.00}} & \textcolor{red}{\textbf{90.17$\pm$0.19}} & \textcolor{red}{\textbf{94.22$\pm$0.04}} & \textcolor{red}{\textbf{93.22$\pm$0.03}} & \textcolor{red}{\textbf{94.75$\pm$0.01}} & \textcolor{red}{\textbf{96.79$\pm$0.08}} & \textcolor{red}{\textbf{98.37$\pm$0.07}} & 74.11$\pm$2.32 & \textcolor{red}{\textbf{68.55$\pm$0.16}} & \textcolor{purple}{\underline{65.69$\pm$1.10}} & \textcolor{red}{\textbf{98.37$\pm$0.01}} & \textcolor{red}{\textbf{89.38}} \\
\midrule
\textbf{\method{} (Ours)} & 98.55$\pm$0.15 & 98.60$\pm$0.12 & 87.48$\pm$1.64 & 89.89$\pm$0.64 & 91.95$\pm$0.05 & 94.28$\pm$0.12 & 94.54$\pm$0.81 & 65.29$\pm$5.01 & 70.31$\pm$0.54 & 63.32$\pm$0.54 & 53.14$\pm$0.72 & 97.71$\pm$0.11 & 83.76 \\
\midrule\midrule
\multicolumn{14}{c}{\textbf{Non-Parametric Recency \& Memorization Controls (Test AP Across All Three Negative Sampling Strategies)}} \\
\midrule
EdgeBank$_{\text{tw}}$ (Random)    & 86.86 & 91.14 & 57.97 & 79.29 & 83.53 & 60.94 & 75.68 & 64.55 & 58.39 & 60.18 & 57.12 & 89.23 & 72.07 \\
\texttt{LastSeenRecency} (Random)  & 90.95 & 95.52 & 63.28 & 88.02 & 88.06 & 91.92 & 78.02 & 65.26 & 60.36 & 61.38 & 58.84 & 97.04 & 78.22 \\
\midrule
EdgeBank$_{\text{tw}}$ (Historical) & 71.26 & 69.93 & 57.29 & 68.96 & 68.37 & 71.41 & 65.08 & 63.83 & 63.26 & 73.02 & 70.54 & 76.71 & 68.31 \\
\texttt{LastSeenRecency} (Historical) & 85.03 & 85.71 & 66.15 & 85.68 & 86.83 & 98.94 & 75.11 & 64.68 & 67.34 & 83.20 & 86.51 & 97.04 & 81.85 \\
\midrule
EdgeBank$_{\text{tw}}$ (Inductive)  & 46.43 & 46.90 & 41.92 & 46.07 & 53.71 & 69.53 & 43.26 & 59.54 & 64.99 & 55.64 & 54.51 & 49.25 & 52.65 \\
\texttt{LastSeenRecency} (Inductive) & 72.53 & 70.53 & 56.35 & 69.50 & 79.59 & 98.96 & 62.19 & 59.30 & 69.07 & 60.47 & 66.41 & 94.19 & 71.59 \\
\bottomrule
\end{tabular}
}
\end{table*}

\begin{table*}[tbp]
\centering
\caption{Matched $2\times 2$ baseline controls isolating architecture from the causal past-edge training curriculum on UCI and Wikipedia (Test AP, \%). \method{} reports 3-seed $\text{Mean}\pm\text{Std}$; DyGFormer and GraphMixer report single-run (Seed~0) results under official dataset configurations with non-binding 60-epoch / patience-12 budgets. Best per protocol/dataset in \textcolor{red}{\textbf{bold red}}; second-best in \textcolor{purple}{\underline{underlined purple}}.}
\label{tab:matched_2x2}
\small
\resizebox{\textwidth}{!}{
\begin{tabular}{@{}ll|cccc|cccc|ccc@{}}
\toprule
& & \multicolumn{4}{c|}{\textbf{Random-Only Training ($\rho_{\text{hard}}=0.0$)}} & \multicolumn{4}{c|}{\textbf{Causal Curriculum ($\rho_{\text{hard}}=0.5$)}} & \multicolumn{3}{c}{\textbf{Curriculum Gain ($\Delta$)}} \\
\cmidrule(lr){3-6} \cmidrule(lr){7-10} \cmidrule(lr){11-13}
\textbf{Dataset} & \textbf{Model} & \textbf{Rand} & \textbf{Ind} & \textbf{Hist} & \textbf{NN-Ind} & \textbf{Rand} & \textbf{Ind} & \textbf{Hist} & \textbf{NN-Ind} & $\Delta$\textbf{Rand} & $\Delta$\textbf{Ind} & $\Delta$\textbf{Hist} \\
\midrule
\multirow{3}{*}{\textbf{UCI}}
& \textbf{\method{} (Ours)} & \textcolor{red}{\textbf{96.73$\pm$0.04}} & \textcolor{red}{\textbf{81.02$\pm$0.45}} & \textcolor{red}{\textbf{88.48$\pm$0.30}} & \textcolor{red}{\textbf{81.64$\pm$0.43}} & \textcolor{red}{\textbf{94.54$\pm$0.81}} & \textcolor{red}{\textbf{86.34$\pm$1.75}} & \textcolor{red}{\textbf{92.42$\pm$1.86}} & \textcolor{red}{\textbf{87.03$\pm$2.24}} & $-2.19$ & $+5.32$ & $+3.94$ \\
& DyGFormer & \textcolor{purple}{\underline{95.82}} & 70.72 & 80.59 & 72.28 & \textcolor{purple}{\underline{94.00}} & 75.22 & 84.99 & 76.03 & $-1.82$ & $+4.50$ & $+4.40$ \\
& GraphMixer & 93.38 & \textcolor{purple}{\underline{79.62}} & \textcolor{purple}{\underline{83.80}} & \textcolor{purple}{\underline{81.20}} & 90.55 & \textcolor{purple}{\underline{82.40}} & \textcolor{purple}{\underline{88.73}} & \textcolor{purple}{\underline{84.31}} & $-2.83$ & $+2.78$ & $+4.93$ \\
\midrule
\multirow{3}{*}{\textbf{Wikipedia}}
& \textbf{\method{} (Ours)} & \textcolor{red}{\textbf{99.25$\pm$0.02}} & \textcolor{purple}{\underline{72.83$\pm$1.98}} & \textcolor{purple}{\underline{85.73$\pm$0.83}} & \textcolor{purple}{\underline{73.90$\pm$1.48}} & \textcolor{red}{\textbf{98.55$\pm$0.15}} & \textcolor{purple}{\underline{93.28$\pm$0.76}} & \textcolor{red}{\textbf{95.87$\pm$0.04}} & \textcolor{purple}{\underline{90.98$\pm$0.47}} & $-0.70$ & $+20.45$ & $+10.14$ \\
& DyGFormer & \textcolor{purple}{\underline{99.06}} & 72.80 & 78.44 & 68.11 & \textcolor{purple}{\underline{98.26}} & \textcolor{red}{\textbf{93.84}} & 93.79 & 89.30 & $-0.80$ & $+21.04$ & $+15.35$ \\
& GraphMixer & 97.01 & \textcolor{red}{\textbf{88.34}} & \textcolor{red}{\textbf{90.95}} & \textcolor{red}{\textbf{86.57}} & 96.04 & 91.90 & \textcolor{purple}{\underline{94.63}} & \textcolor{red}{\textbf{91.35}} & $-0.97$ & $+3.56$ & $+3.68$ \\
\bottomrule
\end{tabular}
}
\end{table*}

\begin{table*}[tbp]
\centering
\caption{Complete 3-seed Test ROC-AUC (\%) and unseen New-Node Test AP / ROC-AUC (\%) for \method{} across the twelve datasets.}
\label{tab:auc_full}
\small
\begin{tabular}{@{}l|ccc|cc@{}}
\toprule
& \multicolumn{3}{c|}{\textbf{Transductive Test ROC-AUC (3-seed)}} & \multicolumn{2}{c}{\textbf{Unseen New-Node Test (3-seed)}} \\
\cmidrule(lr){2-4} \cmidrule(lr){5-6}
\textbf{Dataset} & \textbf{Random AUC} & \textbf{Inductive AUC} & \textbf{Historical AUC} & \textbf{New-Node AP} & \textbf{New-Node AUC} \\
\midrule
Wikipedia & 98.47$\pm$0.19 & 90.63$\pm$1.13 & 94.90$\pm$0.09 & 90.98$\pm$0.47 & 87.61$\pm$0.89 \\
Reddit    & 98.53$\pm$0.12 & 89.08$\pm$0.77 & 89.20$\pm$0.24 & 77.40$\pm$0.45 & 73.09$\pm$0.69 \\
MOOC      & 87.83$\pm$1.83 & 91.50$\pm$1.99 & 96.42$\pm$0.51 & 93.51$\pm$1.35 & 92.97$\pm$1.41 \\
LastFM    & 89.11$\pm$0.63 & 73.74$\pm$2.98 & 90.40$\pm$0.57 & 83.52$\pm$1.02 & 78.34$\pm$1.80 \\
Enron     & 93.07$\pm$0.04 & 82.63$\pm$0.31 & 85.99$\pm$0.55 & 81.87$\pm$0.40 & 78.62$\pm$0.39 \\
SocialEvo & 96.11$\pm$0.07 & 99.25$\pm$0.05 & 99.21$\pm$0.06 & 98.85$\pm$0.05 & 98.70$\pm$0.03 \\
UCI       & 93.47$\pm$1.15 & 82.51$\pm$1.62 & 89.88$\pm$2.39 & 87.03$\pm$2.24 & 83.17$\pm$2.45 \\
CanParl   & 67.12$\pm$8.66 & 67.30$\pm$9.08 & 66.63$\pm$12.82 & 55.75$\pm$1.37 & 52.52$\pm$2.82 \\
USLegis   & 77.13$\pm$0.54 & 88.35$\pm$0.30 & 91.44$\pm$0.53 & 57.38$\pm$2.75 & 56.71$\pm$2.87 \\
UNTrade   & 68.58$\pm$1.33 & 82.76$\pm$1.58 & 82.44$\pm$1.93 & 69.43$\pm$0.46 & 72.16$\pm$0.22 \\
UNVote    & 54.80$\pm$1.24 & 57.33$\pm$1.43 & 62.15$\pm$5.08 & 54.84$\pm$2.62 & 55.02$\pm$3.24 \\
Contacts  & 98.15$\pm$0.09 & 97.20$\pm$0.14 & 98.61$\pm$0.12 & 96.47$\pm$0.12 & 96.76$\pm$0.08 \\
\midrule
\textbf{Macro Avg.} & \textbf{85.20} & \textbf{83.52} & \textbf{87.27} & \textbf{78.92} & \textbf{77.14} \\
\bottomrule
\end{tabular}
\end{table*}

\section{Negative Sampling Definitions, Significance Tests, and Sequence-Scaling Measurements}
\label{app:nss_defs}

\subsection{DyGLib Negative Sampling Definitions}
Following upstream DyGLib~\cite{yu2023dygformer} and Poursafaei et al.~\cite{poursafaei2022edgebank}, let $\mathcal{E}_{\text{obs}}$ denote unique edges observed before the evaluation period (up to the end of training for validation, and up to the end of validation for testing), $\mathcal{E}_{\text{hist}}(b)$ denote unique edges observed in all batches prior to evaluation batch $b$, and $\mathcal{E}_{\text{cur}}(b)$ denote positive edges active in batch $b$:
\begin{enumerate}[leftmargin=*,itemsep=1pt]
\item \textbf{Random NS:} Negative destinations are sampled uniformly over the split's node pool.
\item \textbf{Historical NS:} Negatives are drawn from edges observed before the current batch that are inactive in it, $\mathcal{E}_{\text{hist}}(b) \setminus \mathcal{E}_{\text{cur}}(b)$. If the candidate pool has fewer edges than the batch size, all candidates are kept and the remainder is filled with random edges.
\item \textbf{Inductive NS:} Negatives are drawn from edges observed before the current batch \emph{but not before the evaluation period} that are inactive in the current batch, $(\mathcal{E}_{\text{hist}}(b) \setminus \mathcal{E}_{\text{obs}}) \setminus \mathcal{E}_{\text{cur}}(b)$, with the same random fallback.
\end{enumerate}
For the two long-window datasets evaluated at $B=100$ (USLegis and CanParl) rather than $B=200$, direct batch-size parity checks show that non-parametric scores shift by at most $\pm 0.64$ AP points, which does not alter any ranking conclusion.

\subsection{Exact Pairwise Wilcoxon Signed-Rank Tests}
Table~\ref{tab:wilcoxon_app} reports exact two-sided Wilcoxon signed-rank statistics (computed by exact enumeration over all $2^{12}=4{,}096$ sign assignments across the 12 benchmarks~\cite{demsar2006statistical}) comparing \method{} against DyGFormer, GraphMixer, and \texttt{LastSeenRecency} on Historical and Inductive NS.

\begin{table}[tbp]
\centering
\caption{Exact two-sided Wilcoxon signed-rank tests across the twelve datasets ($N{=}12$) comparing \method{} against DyGFormer, GraphMixer, and \texttt{LastSeenRecency} on Historical and Inductive NS.}
\label{tab:wilcoxon_app}
\small
\resizebox{\columnwidth}{!}{
\begin{tabular}{@{}llcccc@{}}
\toprule
\textbf{Comparison} & \textbf{NSS} & \textbf{$W^+ / W^-$} & \textbf{Exact $p$} & \textbf{Wins} & \textbf{$\Delta$Macro AP} \\
\midrule
\method{} vs.\ GraphMixer       & Ind  & $76.0 / 2.0$  & \textbf{0.0015} & 11/12 & $+7.41$ \\
\method{} vs.\ \texttt{Recency} & Ind  & $72.0 / 6.0$  & \textbf{0.0068} & 11/12 & $+12.31$ \\
\method{} vs.\ DyGFormer        & Ind  & $66.0 / 12.0$ & \textbf{0.0342} & 11/12 & $+4.64$ \\
\midrule
\method{} vs.\ GraphMixer       & Hist & $74.0 / 4.0$  & \textbf{0.0034} & 11/12 & $+9.32$ \\
\method{} vs.\ DyGFormer        & Hist & $63.0 / 15.0$ & 0.0640 & 10/12 & $+4.54$ \\
\method{} vs.\ \texttt{Recency} & Hist & $61.0 / 17.0$ & 0.0923 &  9/12 & $+5.32$ \\
\bottomrule
\end{tabular}
}
\end{table}

\subsection{Sequence-Encoder Scaling Measurements}
Table~\ref{tab:scaling_app} reports the latency and peak GPU memory measurements plotted in Figure~\ref{fig:cuda_scaling} on an NVIDIA RTX~3090 GPU ($B=64$, $K=64$, 2 layers, FP32, median over 6--10 forward+backward iterations after warmup).

\begin{table*}[tbp]
\centering
\caption{RTX~3090 sequence-encoder scaling measurements ($B{=}64, K{=}64$, 2 layers) comparing \method{} chunked RWKV-6 against DyGFormer TransformerEncoder at full resolution ($p{=}1$), patch size $p{=}2$, and adaptive patching ($T_{\text{eff}}{=}32$).}
\label{tab:scaling_app}
\small
\resizebox{\textwidth}{!}{
\begin{tabular}{@{}r|cc|cc|cc|cc@{}}
\toprule
& \multicolumn{2}{c|}{\textbf{\method{} RWKV-6 ($K{=}64$)}} & \multicolumn{2}{c|}{\textbf{DyGFormer TF ($p{=}1$)}} & \multicolumn{2}{c|}{\textbf{DyGFormer TF ($p{=}2$)}} & \multicolumn{2}{c}{\textbf{DyGFormer TF ($T_{\text{eff}}{=}32$)}} \\
\cmidrule(lr){2-3} \cmidrule(lr){4-5} \cmidrule(lr){6-7} \cmidrule(lr){8-9}
\textbf{$L$} & \textbf{Latency} & \textbf{Peak Memory} & \textbf{Latency} & \textbf{Peak Memory} & \textbf{Latency} & \textbf{Peak Memory} & \textbf{Latency} & \textbf{Peak Memory} \\
\midrule
32   &   8.05\,ms &    71.2\,MB &   4.42\,ms &     89.1\,MB &  6.05\,ms &    55.5\,MB & 5.19\,ms & 89.1\,MB \\
64   &  10.63\,ms &   140.1\,MB &   5.95\,ms &    157.8\,MB &  4.49\,ms &    89.1\,MB & 4.37\,ms & 89.1\,MB \\
128  &  13.13\,ms &   286.7\,MB &   6.81\,ms &    304.3\,MB &  4.12\,ms &   157.8\,MB & 4.07\,ms & 89.1\,MB \\
256  &  22.47\,ms &   571.8\,MB &  14.02\,ms &    612.5\,MB &  6.77\,ms &   304.3\,MB & 5.88\,ms & 89.1\,MB \\
512  &  43.00\,ms & 1,142.2\,MB &  30.77\,ms &  1,334.6\,MB & 13.89\,ms &   613.5\,MB & 4.25\,ms & 89.1\,MB \\
1024 &  88.00\,ms & 2,280.9\,MB &  74.74\,ms &  3,882.8\,MB & 30.49\,ms & 1,333.6\,MB & 5.06\,ms & 89.1\,MB \\
2048 & 224.87\,ms & 4,497.7\,MB & 208.61\,ms & 12,864.3\,MB & 74.66\,ms & 3,882.8\,MB & 5.65\,ms & 89.1\,MB \\
\bottomrule
\end{tabular}
}
\end{table*}

\section{DeXposure Event-Stream Formulation, Role Discovery, and Future Directions}
\label{app:dexposure_details}

\subsection{DTDG-to-CTDG Event Stream Reconstruction}
\begin{figure}[tbp]
    \centering
    \includegraphics[width=\linewidth]{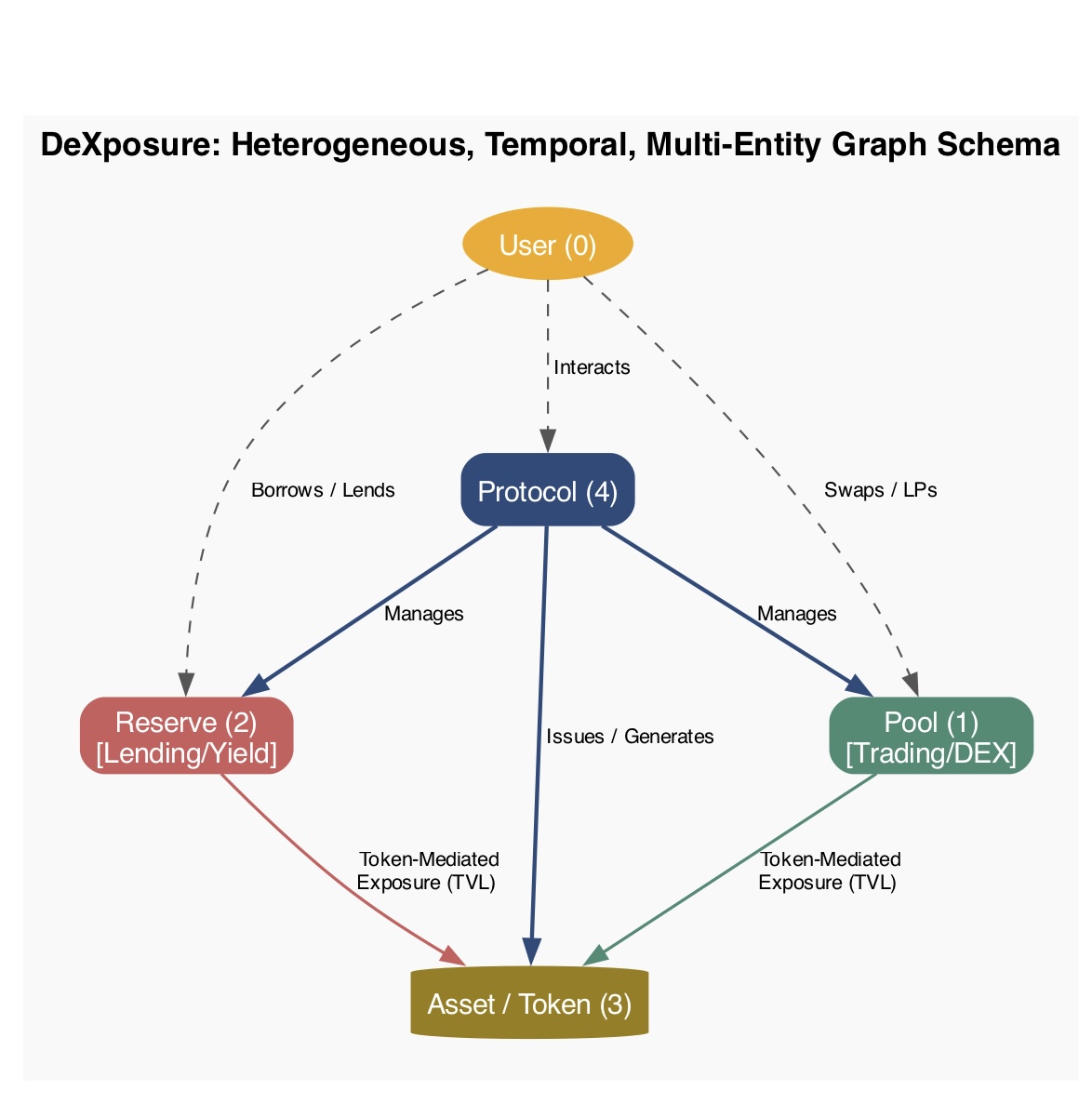}
    \caption{Overview of entity types (Users, Pools, Reserves, Assets, Protocols) and credit-exposure dynamics within the DeXposure DeFi network~\cite{wu2025dexposure}.}
    \label{fig:dexposure_entities}
\end{figure}

\begin{figure}[tbp]
    \centering
    \includegraphics[width=\linewidth]{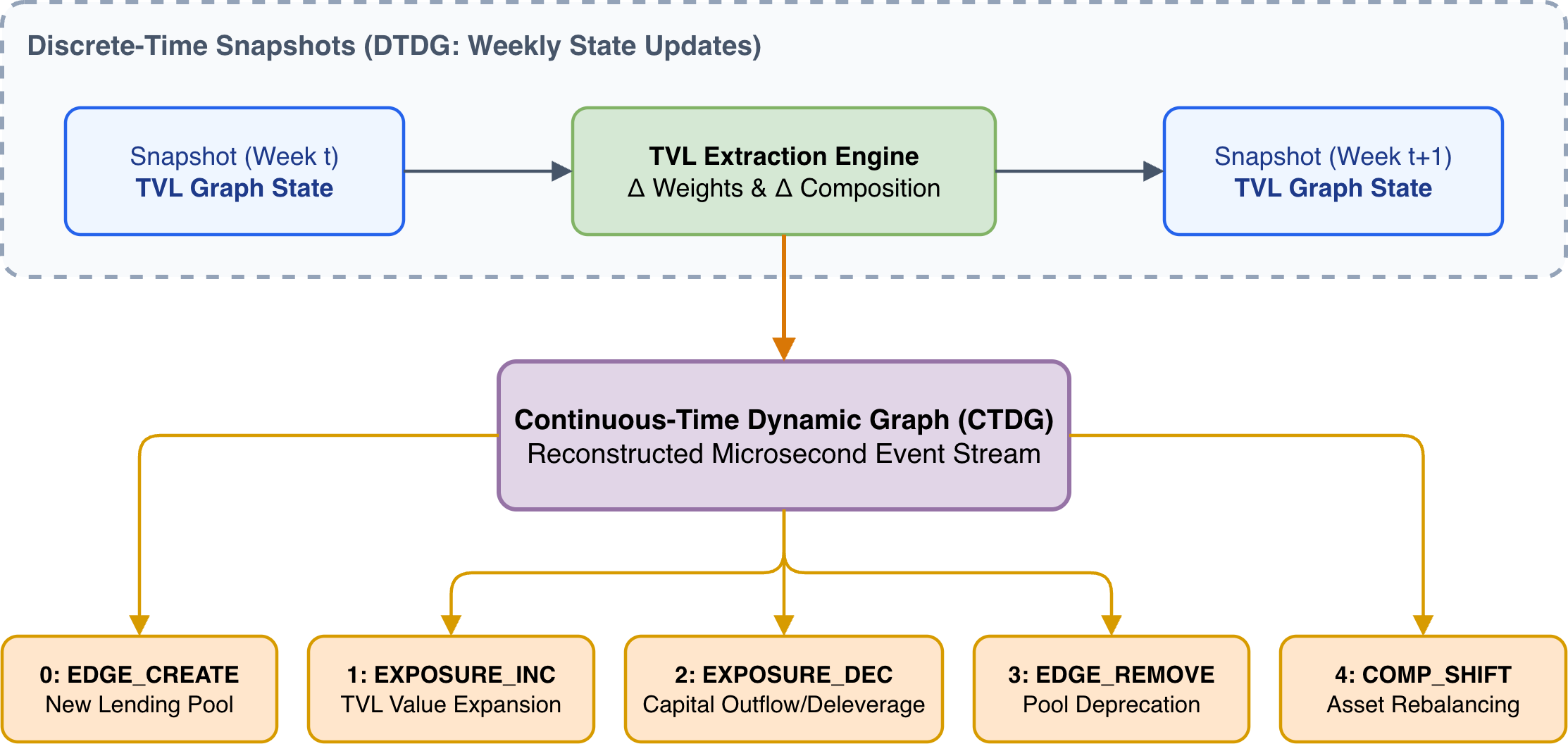}
    \caption{Reconstruction of the continuous-time DeXposure event stream ($12.58$M events) from weekly snapshots by differencing consecutive states into five explicit event types.}
    \label{fig:dexposure_schema}
\end{figure}

A practical challenge in applying continuous-time models to decentralized finance (DeFi) credit monitoring is temporal quantization. The raw DeXposure dataset~\cite{wu2025dexposure} is released as weekly Discrete-Time Dynamic Graph (DTDG) snapshots across $17{,}029$ DeFi entities (users, liquidity pools, reserves, assets, and protocols; Figure~\ref{fig:dexposure_entities}). To construct a chronological CTDG stream compatible with \method{}, we difference consecutive weekly snapshots ($t \to t+1$, Figure~\ref{fig:dexposure_schema}) to derive $12{,}575{,}027$ directed credit-exposure events across five relation types: \texttt{EDGE\_CREATE}, \texttt{EXPOSURE\_INCREASE}, \texttt{EXPOSURE\_DECREASE}, \texttt{EDGE\_REMOVE}, and \texttt{COMPOSITION\_SHIFT}. Each event is encoded with 5-way one-hot relation indicators plus normalized \texttt{delta\_weight} and \texttt{abs\_delta} features, with deterministic microsecond timestamp jittering within each weekly boundary to avoid simultaneous sequence collisions.

\subsection{Automated 5-Relation Head Role Discovery}
To map MVHS heads to interpretable DeFi roles without supervision, we compute each active node's normalized 5-relation event histogram over the DeXposure stream. We then select the top $10\%$ highest-magnitude nodes per active head $h$ (using the accumulated outer-product state $\Delta\mat{M}_{u,\text{acc}}^{(h)}$) and compute overrepresentation ratios relative to the population mean. With $H=8, D_h=16$, three heads carry all memory updates: Head~7 shows $1.70\times$ enrichment in \texttt{EDGE\_CREATE} and $1.34\times$ in \texttt{COMPOSITION\_SHIFT} (``Network Expander''), whereas Heads~4 and~6 show $1.15\text{--}1.20\times$ enrichment in \texttt{EXPOSURE\_INCREASE} and $1.12\times$ in \texttt{EDGE\_REMOVE} (``Market Maker''), leaving Heads~0, 1, 2, 3, and~5 dormant ($0$ writes).

\subsection{Future Extensions}
\label{app:future_directions}
Our experimental results suggest four directions for future work:
\begin{enumerate}[leftmargin=*,itemsep=1pt]
\item \textbf{Load-Balanced Sparse MVHS Routing:} Introducing an auxiliary Mixture-of-Experts load-balancing loss~\cite{fedus2022switch} into the straight-through top-1 head router could reduce the routing collapse into 3 of 8 heads and spread specialization across all $H$ subspaces.
\item \textbf{Real-Time DeFi Systemic Risk Monitoring:} Streaming MVHS inference on live blockchain feeds could track sudden spikes in per-entity Effective Role Rank $\mathcal{R}_{\text{eff}}$. Whether such spikes act as early-warning indicators of liquidity shifts or cross-protocol contagion remains to be tested.
\item \textbf{Hierarchical Multi-Timescale Memory:} Combining event-level MVHS updates with session-level aggregate states could address the single-event per-batch deduplication bottleneck on coarse annual-snapshot graphs (UNVote, CanParl).
\item \textbf{Inference-Time Dynamic Branch Pruning:} Exponential moving averages of the 4-way selective fusion weights $\vect{g}$ could be used to skip low-weight branches on latency-constrained edge hardware~\cite{han2021dynamic}.
\end{enumerate}

\bibliographystyle{IEEEtran}
\bibliography{IEEEabrv,ref}

\end{document}